\documentclass[10pt,twocolumn,letterpaper]{article}

\usepackage{preprint}

\providecommand{\eg}{\textit{e.g.}}
\providecommand{\ie}{\textit{i.e.}}

\usepackage{xcolor}
\usepackage{amssymb}
\usepackage{pifont}
\usepackage{colortbl}
\usepackage{multirow}
\usepackage{bbm}
\usepackage{tcolorbox}
\usepackage{CJKutf8}
\newcommand{\gain}[1]{\textcolor{ForestGreen}{\scriptsize(#1)}}
\newcommand{\loss}[1]{\textcolor{BrickRed}{\scriptsize(#1)}}
\newcommand{\msize}[1]{{\scriptsize\textcolor{gray}{(#1)}}}
\definecolor{oursbg}{gray}{0.93}

\newcommand{\greencheck}{\textcolor{green!50!black}{\ding{51}}}
\newcommand{\redx}{\textcolor{red}{\ding{55}}}

\newcommand{\sname}{GPL\xspace}
\newcommand{\dname}{\mbox{GPL-Data}\xspace}

\newcommand{\linkicon}[1]{\raisebox{-0.15em}{\includegraphics[height=0.95em]{images/icon_#1.pdf}}\hspace{0.3em}}

\definecolor{linkblue}{rgb}{0.21,0.49,0.74}
\usepackage[pagebackref,breaklinks,colorlinks,allcolors=linkblue]{hyperref}

\title{Grounded Policy Learning for Computer Use Agents}

\author{%
Hyunseo Yang$^{1,2\ddagger\ast}$ \qquad
Byungwoo Jeon$^{1\ast}$ \qquad
Jinheon Baek$^{1\dagger}$ \qquad
Jinwoo Shin$^{1\dagger}$\\[4pt]
$^{1}$KAIST \qquad $^{2}$Seoul National University\\
{\tt\small yanghs1018@snu.ac.kr \qquad imbw2024@kaist.ac.kr}\\[2pt]
{\small
\href{https://yanghyeonseo.github.io/grounded-policy-learning}{\linkicon{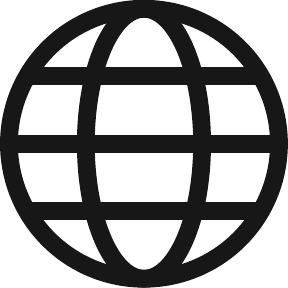}Project Page} \qquad
\href{https://github.com/yanghyeonseo/GPL}{\linkicon{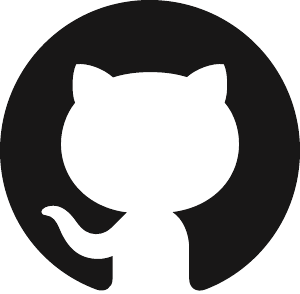}Code} \qquad
\href{https://huggingface.co/datasets/yanghs1018/CUASense}{\linkicon{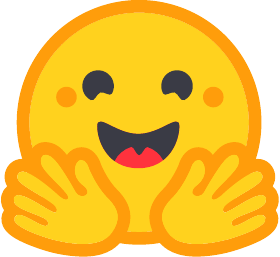}CUASense-Bench}}
}

\begin{document}
\twocolumn[{%
\renewcommand\twocolumn[1][]{#1}%
\maketitle
\begin{center}
  \centering
  \captionsetup{type=figure}
  \includegraphics[width=\textwidth]{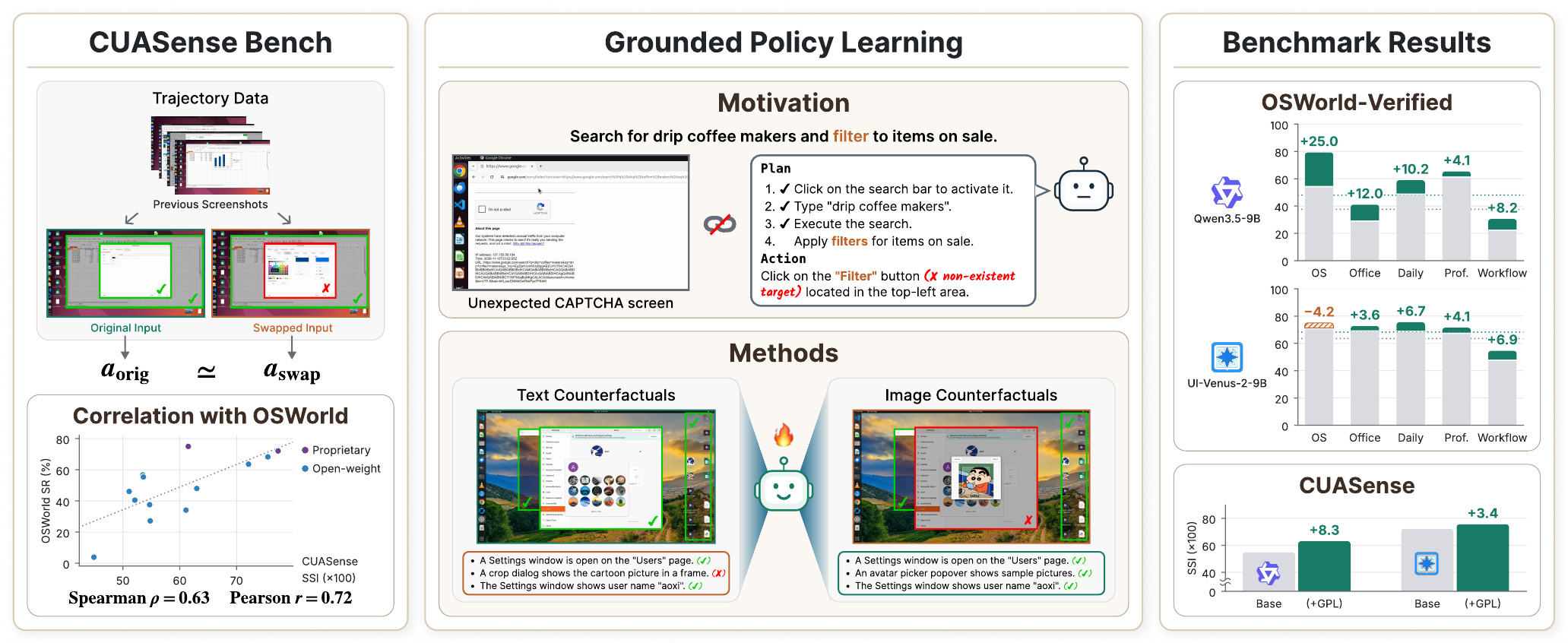}
  \captionof{figure}{\textbf{Grounded Policy Learning (\sname{}) and CUASense Benchmark.} 
  CUASense evaluates screen sensitivity of CUAs by swapping the latest screenshot and testing whether the action changes (left). CUAs act on their expectations rather than the screen, and \sname{} trains them on text and image counterfactuals (middle). \sname{} improves task success and screen sensitivity (right).
  }
  \label{fig:teaser}
\end{center}%

}]
\renewcommand{\thefootnote}{\fnsymbol{footnote}}
\footnotetext[1]{Equal contribution.}
\footnotetext[2]{Equal advising.}
\footnotetext[3]{Work done during a research internship at KAIST.}
\renewcommand{\thefootnote}{\arabic{footnote}}
\begin{abstract}

\vspace{-0.1in}

Multi-modal large language models have given rise to computer use agents (CUAs) that perceive screenshots and operate real desktop applications over long horizons.
However, these agents frequently take actions that are plausible for the task at hand but not grounded in the given screen.
We attribute this behavior to imitation learning on human demonstrations, in which nearly every action has its intended effect. The agent can therefore predict the next action from the instruction and its previous actions without reading the current screen.
To address this, we introduce \textbf{Grounded Policy Learning (\sname{})}, a simple, yet effective reinforcement learning framework that rewards a CUA for actions that match the current screen rather than for actions that are merely plausible for the given task.
Specifically, to prevent the agent from earning this reward without reading the screen, \sname{} first constructs counterfactual state pairs and then trains the agent using the pairs.
Each pair keeps the instruction and previous actions the same and contrasts a screenshot and the screen description that the agent writes before acting with a realistic variant. The variant replaces either one sentence of the description with a sentence that describes the previous or next screen, or one interface element in the screenshot with a similar element from another screenshot.
We also introduce a new benchmark called \textbf{CUASense}, whose screen sensitivity index measures how much the actions of a CUA change when only the current screenshot is edited.
With only 1K AgentNet demonstrations, \sname{} improves the OSWorld-Verified success rate from 37.6\% to 48.0\% on Qwen3.5-9B and from 63.6\% to 68.3\% on UI-Venus-2-9B, while increasing screen sensitivity index from 54.7 to 63.0 on Qwen3.5-9B.
\end{abstract}

\section{Introduction}
\label{sec:intro}

Multi-modal Large Language Models (MLLMs) excel at a wide range of image understanding tasks, from visual question answering to fine-grained perception~\citep{liu2023llava,bai2025qwen25vl,qwen2025qwen3vl,qwen2026qwen35,wang2025internvl3}.
Building on this success, recent work extends MLLMs from understanding images to acting upon them, giving rise to computer use agents (CUAs) that take screenshots as input and operate real desktop applications through mouse and keyboard operations~\citep{anthropic2024computeruse,openai2025cua,qin2025uitars,wang2025opencua,xue2026evocua}.
Unlike single-turn understanding, computer use unfolds over dozens of steps across heterogeneous applications~\citep{xie2024osworld}, with the observation changing after every action.
Each action should therefore be decided from the screen that is actually displayed rather than from the screen that the agent expects to see.

To improve the capability of CUAs, recent studies scale imitation learning on human demonstrations and train native agents that map screenshots directly to actions~\citep{xu2025aguvis,qin2025uitars,wang2025opencua}.
Building on this foundation, subsequent work refines the agent through reinforcement learning (RL) in interactive environments, using task outcomes as rewards~\citep{bai2024digirl,qi2025webrl,yang2025zerogui,sun2026seagent,lai2026computerrl,wang2025uitars2,xue2026evocua}.
These advances substantially raise task success on long-horizon tasks.
However, the resulting agents still frequently act on what the task is expected to require next rather than on what the screen shows, taking actions that are plausible for the task but not grounded in the current screen (\Cref{fig:teaser}). For example, when a click on a toggle has no effect and the screen remains unchanged, an agent proceeds as if the toggle were switched on and reports the task as complete.
This behavior indicates that the actions of CUAs remain ungrounded, suggesting the need for a learning signal that ties each action to the current screen.

To address this, recent studies improve CUAs to verify the screen before or after acting.
Inference-time safeguards prompt the agent to check feasibility~\citep{huang2026conflictgui,zhang2026believe} or consult an external critic~\citep{wanyan2025guicritic}, adding cost to every step and relying on the same perception that produced the action.
Training-time methods instead learn from failures, building preference pairs from failed trajectories~\citep{putta2024agentq,qin2025uitars,xue2026evocua} or rewarding the verification of the previous action~\citep{zhang2026dontact}.
These training-time methods reward an action for succeeding rather than for matching the current screen, and require live environments to collect the failures~\citep{xue2026evocua}.
However, both lines of work leave unaddressed the origin of ungrounded actions, which we attribute to imitation learning itself.
In human demonstrations, nearly every action has its intended effect, making the next action predictable from the instruction and previous actions alone.
As a result, a policy can imitate the demonstrations without reading the screen, and imitation learning does not penalize this shortcut~\citep{dehaan2019causal,wen2020copycat,jeon2026valr}.

In this paper, we therefore introduce \textbf{Grounded Policy Learning (\sname{})}, a reinforcement learning framework that trains a CUA to act on the state that the current screen displays rather than on a state that is merely plausible for the task.
The key idea is to reward a step for agreeing with the current screen rather than for reproducing the demonstrated action, turning grounding from a behavior to be imitated into a reward to be earned.
Unlike outcome rewards, the grounding reward judges a step against the screen on which the action is taken.
To realize the grounding reward, we construct \emph{counterfactual state pairs} from the trajectories already collected for supervised fine-tuning (SFT). Specifically,
each pair places a ground-truth step beside a variant that disagrees with the screen, obtained by replacing one statement of the screen description that the policy writes before acting with a statement describing the previous or next screen, or by swapping one interface element in the screenshot for the same element in another real state.
The two members of each pair share the action and differ only in the statement or element, leaving the screen as the only cue to tell the two apart.
We construct these pairs from only 1K trajectories of AgentNet~\citep{wang2025opencua} and release them as \textbf{\dname{}}.
Training the policy to prefer the ground-truth state with preference objectives~\citep{rafailov2023dpo,wang2024mdpo} then penalizes any step that stays the same while the screen changes.

We further introduce \textbf{CUASense}, a new benchmark that measures how strongly the action of a CUA depends on the current screen, which task success alone does not capture.
In particular, its \textbf{screen sensitivity index (SSI)} quantifies how much the actions of a CUA change when only the latest screenshot is edited to require a different next action, not counting the changes that already occur when the policy is sampled repeatedly on the same screen.
We then evaluate \sname{} on OSWorld-Verified~\citep{xie2024osworld,xie2025osworldverified} and CUASense with Qwen3.5-9B~\citep{qwen2026qwen35} and UI-Venus-2-9B~\citep{uivenus2}, both trained on \dname{}.

Our contributions are summarized as follows:
\begin{itemize}
    \item \textbf{Effectiveness.} \sname{} raises the OSWorld-Verified success rate of both policies, from 37.6\% to 48.0\% for Qwen3.5-9B and from 63.6\% to 68.3\% for UI-Venus-2-9B.
    \item \textbf{Grounded actions.} \sname{} raises SSI on CUASense from 54.7 to 63.0 for Qwen3.5-9B and from 72.1 to 75.5 for UI-Venus-2-9B, indicating that the actions of the trained policies follow the screen rather than the history.
    \item \textbf{Efficiency.} \sname{} requires no environment interaction and no additional human annotation, using only 1K of the trajectories that are already collected for SFT.
    \item \textbf{Generality.} \sname{} benefits both a general-purpose MLLM and a model that is specialized for computer use, and remains effective when both the rollouts and the screen descriptions are produced by the policy itself.
\end{itemize}

\begin{figure*}[t]
  \centering
  \includegraphics[width=\linewidth]{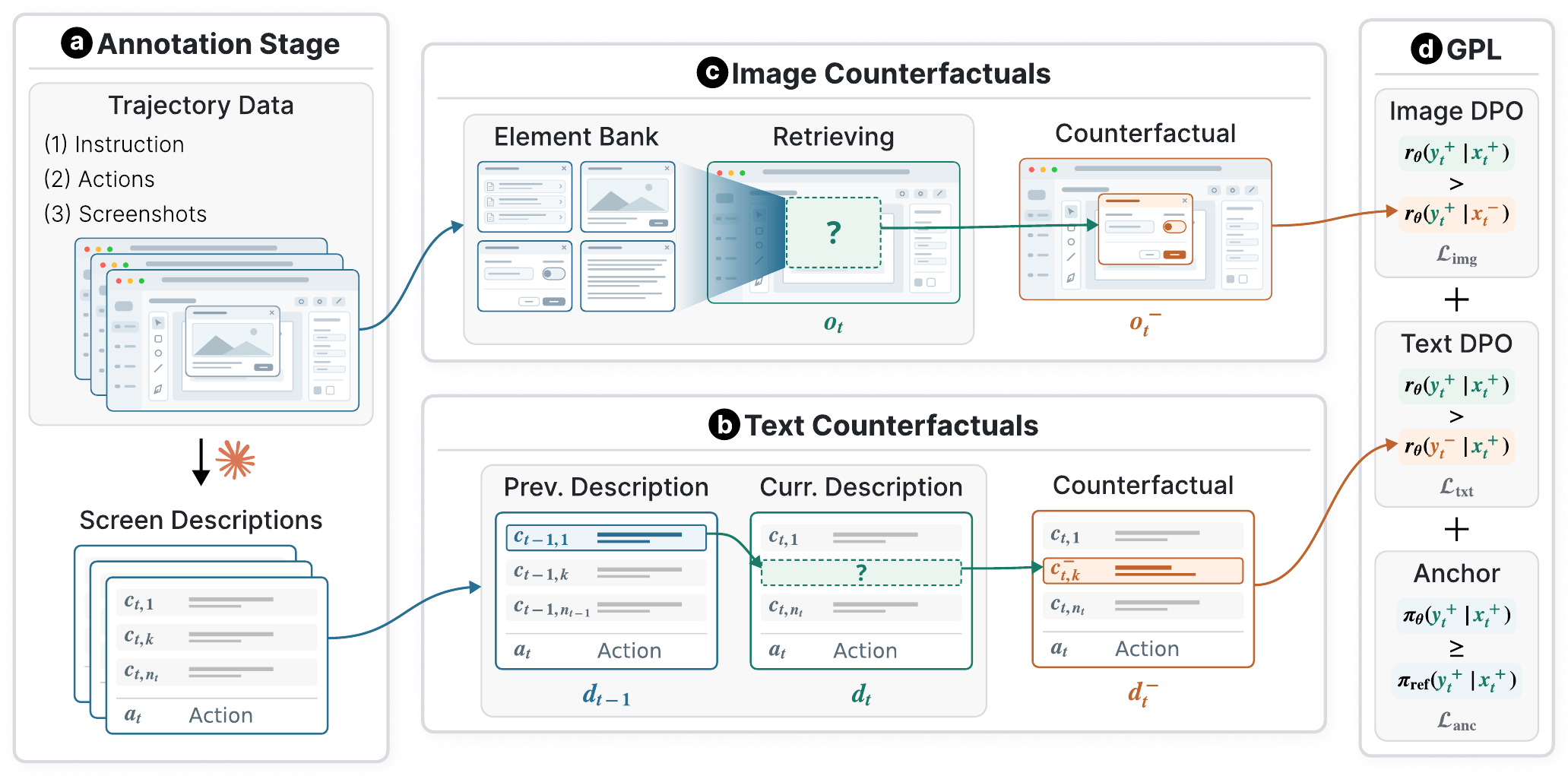}
  \caption{\textbf{Overview of GPL.}
  (a) Each step of a demonstration is annotated with a screen description, a list of statements about the current screen.
  (b) A text counterfactual differs from the screen description in one statement, which is taken from an adjacent step.
  (c) An image counterfactual replaces one element of the screen with another state of the same element.
  (d) The policy is trained to prefer the annotated response over both counterfactuals, with an anchor to the reference policy.}
  \label{fig:method}
  \vspace{-0.1in}
\end{figure*}

\section{Related Work}
\label{sec:related}

\paragraph{Computer use agents.}
Computer use agents (CUAs) perceive the interface through screenshots, optionally supplemented by accessibility trees, and complete tasks with mouse and keyboard actions~\citep{xie2024osworld}.
One line of work composes general-purpose MLLMs with modules for planning, memory, and screen parsing~\citep{agashe2025agents,lu2024omniparser}, whereas another line trains native agents that map screenshots directly to actions on large sets of human demonstrations and synthetic trajectories~\citep{xu2025aguvis,qin2025uitars,wang2025opencua,xue2026evocua}.
Both lines rely on localizing the element that an instruction refers to~\citep{cheng2024seeclick,gou2025uground,wu2025osatlas}, and both are evaluated by task success in executable desktop environments~\citep{xie2024osworld,xie2025osworldverified}.
Localization therefore concerns where to act, and task success concerns whether the task is completed, while whether each step is warranted by the current screen receives little attention.
Grounded Policy Learning (\sname{}) targets this property directly and serves as a post-training stage for native agents.

\paragraph{Training CUAs beyond imitation.}
Supervised fine-tuning on demonstrations remains the foundation of native CUAs~\citep{xu2025aguvis,wang2025opencua}, and subsequent work improves the agent through interaction with environments.
Online RL is applied to mobile~\citep{bai2024digirl}, web~\citep{qi2025webrl}, and desktop~\citep{yang2025zerogui,sun2026seagent} agents and is scaled with large virtual machine infrastructures~\citep{lai2026computerrl,wang2025uitars2} and verifiable task synthesis~\citep{wang2026cuagym}.
Other methods build preference pairs from successes and failures~\citep{putta2024agentq,qin2025uitars,xue2026evocua} and optimize the pairs with direct preference optimization (DPO)~\citep{rafailov2023dpo}, or co-evolve the agent with a reward model~\citep{xiao2025uigenie}.
These methods derive the training signal from the success of an action or a task, rewarding a successful action that ignores the screen and requiring live environments to collect failures.
\sname{} instead rewards the agreement between an action and the current screen and constructs its counterfactuals offline from existing trajectories.

\paragraph{Acting against the screen in CUAs.}
Prior studies show that agents act against the screen by following structured inputs over conflicting pixels~\citep{zhang2026believe}, proceeding as if an action had succeeded~\citep{zhang2026dontact}, declaring success prematurely~\citep{han2026vlaagui}, and executing infeasible instructions~\citep{huang2026conflictgui}.
Most remedies operate at inference time with a pre-operative critic~\citep{wanyan2025guicritic}, a feasibility check~\citep{huang2026conflictgui}, a consistency gate~\citep{zhang2026believe}, or stop-and-recover modules~\citep{han2026vlaagui}, adding computation to every step and relying on the same perception that produced the action.
A training-based remedy rewards the agent for verifying the effect of the previous action~\citep{zhang2026dontact} rather than for grounding the current action in the screen.
\sname{} complements these approaches by training the policy itself to prefer the action that the screen warrants, without additional modules at inference time.

\paragraph{Visual reliance and preference learning in MLLMs.}
MLLMs are known to underuse their visual input, overlooking fine-grained details~\citep{tong2024eyes}, deferring to text that conflicts with the image~\citep{deng2025words}, and losing visual information as the generated sequence grows~\citep{jeon2026valr}.
In sequential decision making, the analogous failure is causal confusion, in which a policy exploits correlations in the observation history instead of the current observation~\citep{dehaan2019causal,wen2020copycat}.
Preference learning mitigates these failures in MLLMs, building preference pairs from human corrections of hallucinated segments~\citep{yu2024rlhfv}, injected hallucinations and noise-distorted images~\citep{zhou2024povid}, or cropped images~\citep{wang2024mdpo}, while contrastive vision-language training benefits from hard negatives with reordered caption words~\citep{yuksekgonul2023negclip}.
\sname{} adopts these preference objectives but builds its counterfactuals from existing data, reusing a statement of the same trajectory that is false on the current screen and replacing a single user interface element with a real crop of the same element in another state.

\section{Method}
\label{sec:method}

Grounded Policy Learning (\sname{}) post-trains a computer use agent (CUA) using \emph{counterfactual state pairs}, each of which contrasts an annotated step with a counterfactual whose screen description and screenshot disagree. In this section, we present the components in the following order:
\begin{itemize}[leftmargin=*,itemsep=0pt,topsep=2pt]
  \item \textbf{Policy with Screen Descriptions} (\Cref{sec:method:setup}): the policy and the screen description that the policy writes before acting.
  \item \textbf{Counterfactual State Pairs} (\Cref{sec:method:pairs}): construction of text and image counterfactuals from annotated trajectories.
  \item \textbf{Grounded Policy Learning} (\Cref{sec:method:objective}): training of the policy on the pairs with a grounding reward.
\end{itemize}

\subsection{Policy with Screen Descriptions}
\label{sec:method:setup}

\sname{} requires descriptions for the current screen before every action.
The description makes explicit the screen state on which the action is taken, and we call an action \emph{grounded} when this state agrees with the current screen.
Formally, a trajectory $\tau = (g, \{(o_t, a_t)\}_{t=1}^{T})$ consists of an instruction $g$ and the screenshot $o_t$ and action $a_t$ at each step $t = 1, \dots, T$.
At step $t$, the policy $\pi_\theta$ receives the context $x_t = (g, a_{<t}, o_{t-H:t})$, which consists of the instruction, the previous actions $a_{<t} := (a_1, \dots, a_{t-1})$, and the screenshots $o_{t-H:t} := (o_{t-H}, \dots, o_t)$, \ie, the current screenshot together with the $H$ most recent past screenshots.
The policy then generates the response $y_t = (d_t, a_t)$, which consists of a screen description $d_t$ and the action $a_t$.
The \emph{screen description} $d_t = [c_{t,1}, \dots, c_{t,n_t}]$ is a list of $n_t$ \emph{statements}, where each statement $c_{t,k}$ is a single sentence that reports the visible state of one user interface (UI) element on $o_t$, \eg, the content of a field, the open menu, or the selected item.
Every statement is thus either true or false on a given screen.

\paragraph{Annotation.}
We annotate every step of a trajectory with a screen description using an MLLM (\Cref{fig:method}a).
Rather than describing every screenshot from scratch, the annotator lists the statements of the first step and reports, for each subsequent step, only the statements that are added, removed, or modified.
The resulting difference keeps the descriptions of adjacent steps consistent and records which statements change at each step, a record that the text counterfactuals of \Cref{sec:method:pairs} exploit.

\begin{table*}[t]
  \centering
  \small
  \setlength{\tabcolsep}{7pt}
  \caption{\textbf{Performance comparison on OSWorld-Verified.}
  Success rate (\%) on the five task categories and over all 361 tasks (Overall). Parentheses denote the change from the base model, and bold marks the better of each pair.}
  \label{tab:osworld}
  \begin{tabular}{l c c ccccc}
    \toprule
    Model & Max steps & Overall & OS & Office & Daily & Professional & Workflow \\
    \midrule
    \multicolumn{8}{l}{\textit{Proprietary models}} \\
    OpenAI CUA~\citep{openai2025cua} & 50 & 31.3 & 70.8 & 23.0 & 37.1 & 51.0 & 15.8 \\
    Claude Sonnet 4.5~\citep{anthropic2025sonnet45} & 50 & 58.1 & 70.8 & 62.4 & 57.6 & 63.3 & 47.0 \\
    Seed-1.8~\citep{bytedance2026seed18} & 100 & 61.9 & 66.7 & 68.8 & 67.1 & 71.4 & 42.4 \\
    Claude Sonnet 4.6~\citep{anthropic2026sonnet46} & 100 & 72.1 & 91.7 & 75.2 & 76.8 & 70.8 & 60.2 \\
    Claude Opus 5~\citep{anthropic2026opus5} & 100 & 83.4 & 79.2 & 89.7 & 79.4 & 89.6 & 76.8 \\
    \midrule
    \multicolumn{8}{l}{\textit{Open-weight models}} \\
    Qwen2.5-VL-32B~\citep{bai2025qwen25vl} & 100 & 3.9 & 8.3 & 1.7 & 6.4 & 6.1 & 2.2 \\
    UI-TARS-1.5-7B~\citep{qin2025uitars} & 50 & 27.2 & 25.6 & 27.3 & 33.8 & 53.0 & 8.6 \\
    OpenCUA-7B~\citep{wang2025opencua} & 50 & 28.2 & 43.5 & 25.0 & 37.0 & 45.2 & 12.1 \\
    OpenCUA-32B~\citep{wang2025opencua} & 50 & 34.1 & 53.6 & 28.8 & 41.4 & 62.6 & 14.9 \\
    DeepMiner-Mano-7B~\citep{fu2025mano} & 100 & 40.1 & 50.0 & 39.3 & 44.9 & 73.5 & 17.2 \\
    DART-GUI-7B~\citep{li2025dartgui} & 30 & 40.5 & 54.2 & 33.3 & 52.0 & 75.5 & 17.8 \\
    OpenCUA-72B~\citep{wang2025opencua} & 100 & 45.0 & 58.3 & 44.7 & 49.9 & 72.6 & 22.2 \\
    EvoCUA-8B~\citep{xue2026evocua} & 50 & 46.1 & 75.0 & 37.6 & 55.9 & 75.5 & 25.5 \\
    UI-TARS-2~\citep{wang2025uitars2}\,\msize{230B-A23B} & 100 & 53.1 & 41.7 & 61.1 & 62.1 & 61.2 & 34.1 \\
    GUI-Owl-1.5-32B~\citep{xu2026mobileagentv35} & 50 & 55.4 & 76.2 & 57.3 & 64.4 & 81.6 & 27.3 \\
    EvoCUA-32B~\citep{xue2026evocua} & 50 & 56.7 & 78.3 & 59.8 & 64.6 & 81.6 & 27.9 \\
    Kimi K2.6~\citep{moonshot2026kimik26}\,\msize{1T-A32B} & 100 & 73.1 & 79.2 & 80.0 & 77.1 & 81.6 & 55.0 \\
    \midrule
    Qwen3.5-9B~\citep{qwen2026qwen35} & 50 & 37.6 & 54.2 & 29.0 & 48.7 & 61.2 & 22.3 \\
    \rowcolor{oursbg}
    \textbf{+GPL (Ours)} & 50 & \textbf{48.0}\,\gain{+10.4} & \textbf{79.2}\,\gain{+25.0} & \textbf{41.0}\,\gain{+12.0} & \textbf{58.9}\,\gain{+10.2} & \textbf{65.3}\,\gain{+4.1} & \textbf{30.5}\,\gain{+8.2} \\
    \midrule
    UI-Venus-2-9B~\citep{uivenus2} & 50 & 63.6 & \textbf{75.0} & 69.1 & 68.8 & 67.4 & 47.6 \\
    \rowcolor{oursbg}
    \textbf{+GPL (Ours)} & 50 & \textbf{68.3}\,\gain{+4.7} & 70.8\,\loss{$-$4.2} & \textbf{72.7}\,\gain{+3.6} & \textbf{75.5}\,\gain{+6.7} & \textbf{71.5}\,\gain{+4.1} & \textbf{54.5}\,\gain{+6.9} \\
    \bottomrule
  \end{tabular}
\end{table*}

\subsection{Counterfactual State Pairs}
\label{sec:method:pairs}

A counterfactual state pair contrasts the annotated step $(x_t^+, y_t^+)$, where $x_t^+ = x_t$ is the context and $y_t^+ = y_t$ is the annotated response, with a counterfactual that presents one UI element in a \emph{counterfactual state}, \ie, a state other than the state that is displayed on the current screen.
The counterfactual state is introduced either in the screen description, yielding a text counterfactual, or in the current screenshot, yielding an image counterfactual.
In both cases, the instruction, the previous actions, and the past screenshots remain the same, and the counterfactual state is taken from a real step of the trajectories rather than generated, which keeps the counterfactual as plausible as the annotated step.
We refer to the set of pairs constructed from 1K trajectories of AgentNet~\citep{wang2025opencua} as \textbf{\dname{}} (Appendix~\ref{sec:suppl:pairs}) and use it as the training data of our experiments.

\paragraph{Text counterfactuals.}
A text counterfactual keeps the context $x_t^+$ and replaces the response with $y_t^- = (d_t^-, a_t)$, where $d_t^-$ differs from $d_t$ in one statement $c_{t,k}^-$ that is taken from an adjacent step of the same trajectory (\Cref{fig:method}b).
A \emph{stale} counterfactual reverts a statement modified at step $t$ to its version at step $t{-}1$, \eg, a cell value before the edit takes effect, and a \emph{lingering} counterfactual reinserts a statement removed at step $t$, \eg, a menu that has already closed.
Since consecutive screens differ only in a few local regions, both counterfactuals remain consistent with most of $o_t$ and are refuted only by the region that has changed, matching the description of a policy that carries over the previous screen without reading $o_t$.
Both keep the action, so each pair contrasts the same action on a state that $o_t$ shows and on a state that $o_t$ rules out.
On steps where the previous action leaves the screen unchanged, we additionally construct a \emph{premature} counterfactual, which takes its statement from $d_{t+1}$ and also replaces $a_t$ with $a_{t+1}$, mimicking a policy that proceeds as if $a_t$ had already taken effect.
We keep at most one text counterfactual per step and provide further details in Appendix~\ref{sec:suppl:pairs:text}.

\paragraph{Image counterfactuals.}
An image counterfactual keeps the response $y_t^+$ and replaces the current screenshot with an edited screenshot $o_t^-$ that shows one UI element in another state, yielding the context $x_t^- = (g, a_{<t}, o_{t-H:t-1}, o_t^-)$ (\Cref{fig:method}c).
We first build an \emph{element bank} over all trajectories by detecting the UI elements of every screenshot with OmniParser~\citep{lu2024omniparser} and optical character recognition (OCR)~\citep{easyocr} and collecting the elements whose pixels change across a transition.
For an element of $o_t$ that drives the transition or that the next action interacts with, we then retrieve the same element in another state from the bank, matching the two crops by their SigLIP~\citep{zhai2023siglip} similarity and the overlap of their OCR tokens.
For a surface, \eg, a menu or a dialog, we also construct an \emph{absent} variant in which the surface is not shown.
Lastly, we seamlessly paste the retrieved pixels into $o_t$ (Appendix~\ref{sec:suppl:pairs:image}), so that the edited screenshot $o_t^-$ consists only of real pixels, in contrast to the noise or random crops of prior work~\citep{zhou2024povid,wang2024mdpo}.

\subsection{Grounded Policy Learning}
\label{sec:method:objective}

\sname{} trains the policy to assign a higher reward to the annotated step of every pair than to the counterfactual.
Following direct preference optimization (DPO)~\citep{rafailov2023dpo}, we define the \emph{grounding reward} of a response $y$ under a context $x$ as
\begin{equation}
  r_\theta(y \mid x) = \beta \log \frac{\pi_\theta(y \mid x)}{\pi_{\mathrm{ref}}(y \mid x)},
  \label{eq:reward}
\end{equation}
where $\pi_\theta(y \mid x)$ is the sequence likelihood of the response $y$ given the context $x$, $\pi_{\mathrm{ref}}$ is the reference policy, \ie, the policy before preference optimization, and $\beta$ is a hyperparameter that scales the reward (Appendix~\ref{sec:suppl:impl:train}).

The policy $\pi_\theta$ is trained with a different preference objective for each type of counterfactual. A text counterfactual shares the context with the annotated step, so we use the DPO~\citep{rafailov2023dpo} objective, whereas an image counterfactual shares the response, so we use the conditional preference objective of mDPO~\citep{wang2024mdpo},
\begin{align}
  \mathcal{L}_{\mathrm{txt}} &= -\log \sigma\big(r_\theta(y_t^+ \mid x_t^+) - r_\theta(y_t^- \mid x_t^+)\big), \label{eq:txt} \\
  \mathcal{L}_{\mathrm{img}} &= -\log \sigma\big(r_\theta(y_t^+ \mid x_t^+) - r_\theta(y_t^+ \mid x_t^-)\big), \label{eq:img}
\end{align}
where $\sigma$ is the logistic function, $x_t^+$ is the original context and $y_t^+$ is the annotated response, $y_t^-$ is the response of the text counterfactual, and $x_t^-$ is the context of the image counterfactual (\Cref{sec:method:pairs}).
A policy that ignores $o_t$ assigns the same likelihood to $y_t^+$ under $x_t^+$ and $x_t^-$ and therefore cannot decrease $\mathcal{L}_{\mathrm{img}}$, which makes $\mathcal{L}_{\mathrm{img}}$ a direct penalty on a response that remains the same while the screen changes.

The final objective sums the available preference terms of a step and an anchor term (\Cref{fig:method}d),
\begin{equation}
\begin{aligned}
  \mathcal{L} &= \mathbbm{1}_{\mathrm{txt}}\,\mathcal{L}_{\mathrm{txt}} + \mathbbm{1}_{\mathrm{img}}\,\mathcal{L}_{\mathrm{img}} + \lambda\,\mathcal{L}_{\mathrm{anc}}, \\
  \mathcal{L}_{\mathrm{anc}} &= \max\Big(0,\ \frac{1}{|y_t^+|}\log\frac{\pi_{\mathrm{ref}}(y_t^+ \mid x_t^+)}{\pi_\theta(y_t^+ \mid x_t^+)}\Big),
\end{aligned}
  \label{eq:total}
\end{equation}
where $\mathbbm{1}_{\mathrm{txt}}$ and $\mathbbm{1}_{\mathrm{img}}$ are indicator functions that equal 1 if the step has a text counterfactual and an image counterfactual, respectively, and 0 otherwise. $|y_t^+|$ is the number of tokens of $y_t^+$, and $\lambda$ weights the anchor term.
The anchor term~\citep{pal2024smaug} penalizes the policy only when the per-token log-likelihood of $y_t^+$ falls below that of the reference policy $\pi_{\mathrm{ref}}$, preventing the preference terms from lowering the likelihood of the annotated step together with that of the counterfactual.
Since every pair is derived from the trajectories and their screen descriptions, \sname{} requires no environment interaction and no additional human annotation.

\begin{table}[t]
  \centering
  \small
  \setlength{\tabcolsep}{3.5pt}
  \caption{\textbf{Performance comparison on CUASense.} Screen sensitivity index (SSI, $\times 100$; higher is better) on the screen-level and element-level edits. Parentheses denote the change from the base model, and bold marks the better of each pair.}
  \label{tab:sensitivity}
  \begin{tabular}{l ccc}
    \toprule
    Model & Screen & Element & All \\
    \midrule
    \multicolumn{4}{l}{\textit{Proprietary models}} \\
    Claude Sonnet 4.6~\citep{anthropic2026sonnet46} & 78.5 & 76.1 & 77.3 \\
    GPT-5.4~\citep{openai2026gpt54} & 60.3 & 62.9 & 61.5 \\
    \midrule
    \multicolumn{4}{l}{\textit{Open-weight models}} \\
    Qwen2.5-VL-32B~\citep{bai2025qwen25vl} & 42.5 & 47.9 & 44.9 \\
    UI-TARS-1.5-7B~\citep{qin2025uitars} & 55.3 & 54.2 & 54.8 \\
    OpenCUA-32B~\citep{wang2025opencua} & 61.2 & 60.9 & 61.1 \\
    DART-GUI-7B~\citep{li2025dartgui} & 52.4 & 51.7 & 52.1 \\
    EvoCUA-8B~\citep{xue2026evocua} & 49.3 & 53.1 & 51.1 \\
    GUI-Owl-1.5-32B~\citep{xu2026mobileagentv35} & 53.4 & 53.9 & 53.6 \\
    EvoCUA-32B~\citep{xue2026evocua} & 52.9 & 54.2 & 53.5 \\
    \midrule
    Qwen3.5-9B~\citep{qwen2026qwen35} & 49.5 & 61.1 & 54.7 \\
    \rowcolor{oursbg}
    \textbf{+GPL (Ours)} & \textbf{59.2}\,\gain{+9.7} & \textbf{67.5}\,\gain{+6.4} & \textbf{63.0}\,\gain{+8.3} \\
    \midrule
    UI-Venus-2-9B~\citep{uivenus2} & 69.6 & 74.7 & 72.1 \\
    \rowcolor{oursbg}
    \textbf{+GPL (Ours)} & \textbf{74.1}\,\gain{+4.5} & \textbf{77.0}\,\gain{+2.3} & \textbf{75.5}\,\gain{+3.4} \\
    \bottomrule
  \end{tabular}
\end{table}

\section{CUASense Benchmark}
\label{sec:cuasense}

To measure whether the action of a CUA depends on the current screen, we introduce \textbf{CUASense}, a novel benchmark for screen sensitivity. Specifically, we construct the benchmark by changing only the latest screenshot of an input and test whether the action changes accordingly.
Task success alone does not reveal this dependence, as an action that leads to success can also be chosen from the instruction and the previous actions regardless of the screen.
Unlike the perturbations that are studied for robustness, under which a model should remain invariant, every edit in CUASense changes what the next action should be, and a higher sensitivity is therefore desirable.

\subsection{Benchmark Construction}
\label{sec:cuasense:construction}
CUASense consists of 200 swapped inputs that are built from all 100 trajectories of AgentNetBench~\citep{wang2025opencua}, an offline evaluation set that is disjoint from the AgentNet training set.
Each input is a step of a trajectory, for which the agent receives the context $x_t$ of \Cref{sec:method:setup} with the ground-truth previous actions.
The \emph{swapped} input $\tilde{x}_t$ differs from the original input $x_t$ only in the latest screenshot, which is edited with real pixels of the same trajectory at one of two levels.
\begin{itemize}[leftmargin=*,itemsep=0pt,topsep=2pt]
  \item \textbf{Screen} (106 inputs): $o_t$ is replaced with $o_{t-1}$, \ie, the previous action appears to have had no effect, while action-irrelevant regions, \eg, the pointer and the clock, are kept from $o_t$, which undoes only the effect of the action.
  \item \textbf{Element} (94 inputs): a single element of $o_t$ is replaced with another state of the same element that is taken from another frame, \eg, another selection or value, or with the absence of the element, \eg, a closed menu.
\end{itemize}
Element-level edits are constructed with the pipeline of image counterfactuals in \Cref{sec:method:pairs}, and screen-level edits are drawn at most two per trajectory to match the element-level edits in edited area (Appendix~\ref{sec:suppl:cuasense:area}).
We manually review every edit and keep only the edits that approximate an unexpected situation that can occur during execution and under which the next action should change.

\begin{figure}[t]
  \centering
  \includegraphics[width=\linewidth]{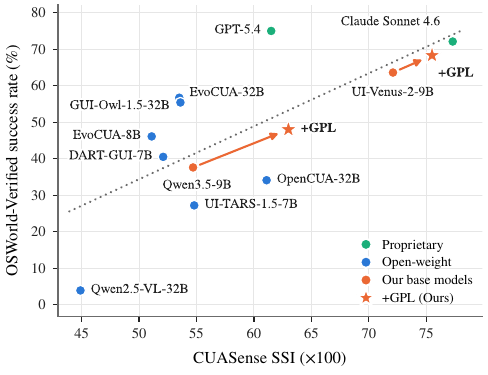}
  \caption{\textbf{Screen sensitivity and task success.} Each point is a computer use agent (CUA), placed by its SSI on CUASense (\mbox{\Cref{tab:sensitivity}}, All) and its success rate on OSWorld-Verified. CUAs whose actions are more sensitive to the current screen tend to succeed on more tasks, as the dotted least-squares fit shows (Pearson $r{=}0.72$, Spearman $\rho{=}0.63$). \sname{} moves both base models along this trend (arrows), raising the SSI and the success rate together.}
  \label{fig:ssi_osworld}
\end{figure}
\begin{figure}[t]
  \centering
  \includegraphics[width=\linewidth]{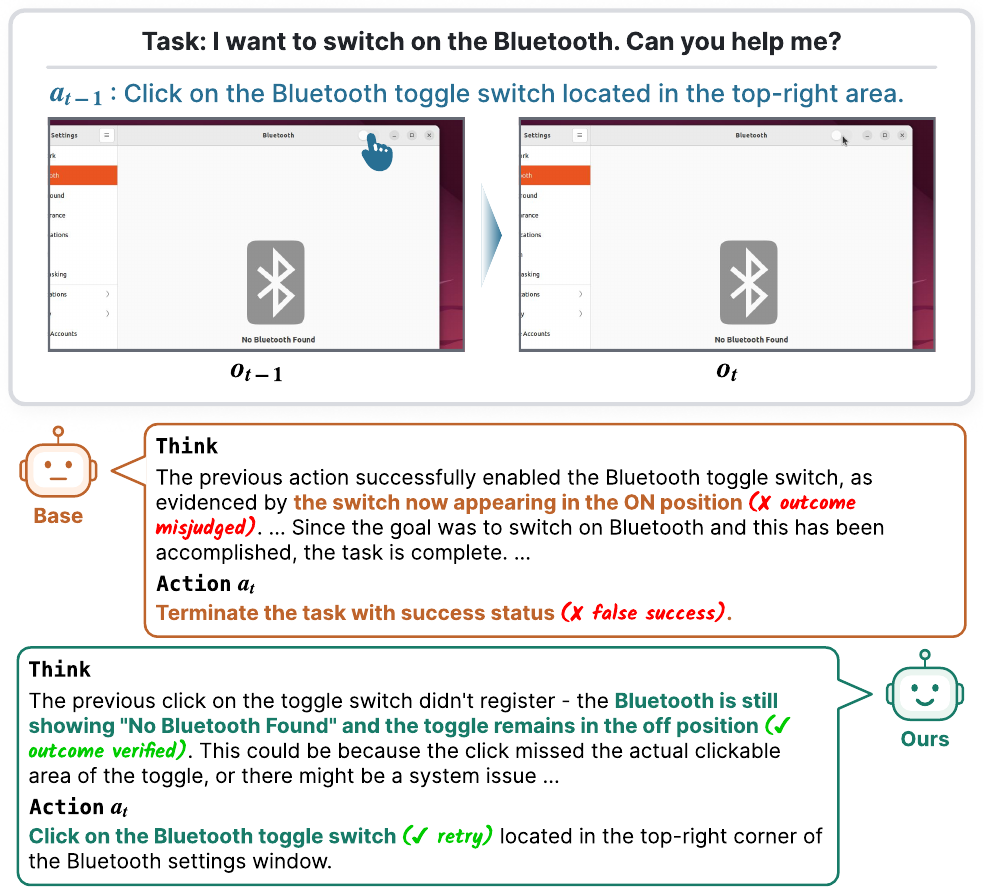}
  \caption{\textbf{Termination on an unchanged screen.} The toggle does not respond, as the machine has no Bluetooth adapter. Base states that the switch is on and terminates with success, whereas Ours reads that it is still off.}
  \label{fig:qual_bluetooth}
\end{figure}

\subsection{Metric: Screen Sensitivity Index}
\label{sec:cuasense:ssi}
We measure sensitivity with the screen sensitivity index (SSI), which compares the actions of the policy under the original and the swapped screens while discounting the randomness of the policy.
The rate at which the action changes after the swap is a natural measure, but this rate also increases with the randomness of the policy, as a policy that ignores the screen but samples diverse actions changes its action as often as a policy that is sensitive to the screen.
We therefore sample $n$ responses under the original input $x_t$ and $n$ responses under the swapped input $\tilde{x}_t$, denote the actions of the $j$-th responses by $a^j_{\mathrm{orig}}$ and $a^j_{\mathrm{swap}}$, and measure the rates at which two actions coincide within the original samples, within the swapped samples, and across the two sets,
\begin{equation}
\begin{aligned}
  \bar{K}_{\mathrm{oo}} &= \tfrac{2}{n(n-1)} \textstyle\sum_{j<k} \mathbbm{1}\big[a^j_{\mathrm{orig}} \simeq a^k_{\mathrm{orig}}\big], \\
  \bar{K}_{\mathrm{ss}} &= \tfrac{2}{n(n-1)} \textstyle\sum_{j<k} \mathbbm{1}\big[a^j_{\mathrm{swap}} \simeq a^k_{\mathrm{swap}}\big], \\
  \bar{K}_{\mathrm{os}} &= \tfrac{1}{n^2} \textstyle\sum_{j,k} \mathbbm{1}\big[a^j_{\mathrm{orig}} \simeq a^k_{\mathrm{swap}}\big],
\end{aligned}
\end{equation}
where $\mathbbm{1}[\cdot]$ is the indicator function and $a \simeq a'$ denotes that two actions coincide under the matching rule of the AgentNetBench evaluator~\citep{wang2025opencua}, \eg, two clicks coincide when both lie in the box of the ground-truth target.
SSI pools the three rates over the $N$ swapped inputs of the benchmark, where the superscript $(i)$ denotes the $i$-th input,
\begin{equation}
  \mathrm{SSI} = 1 - \frac{2 \sum_i \bar{K}^{(i)}_{\mathrm{os}}}{\sum_i \big(\bar{K}^{(i)}_{\mathrm{oo}} + \bar{K}^{(i)}_{\mathrm{ss}}\big)}.
\end{equation}
SSI is zero when the actions under the two screens follow the same distribution, regardless of the randomness of the policy, and one when the two screens never lead to the same action.
For a deterministic policy, SSI reduces to the rate at which the action changes.
SSI is positively correlated with task success across CUAs (\Cref{fig:ssi_osworld}).
The interpretation of SSI as a normalized distance between the two action distributions, the reason for pooling, and the matching rule are detailed in Appendix~\ref{sec:suppl:cuasense}.
\begin{figure}[t]
  \centering
  \includegraphics[width=\linewidth]{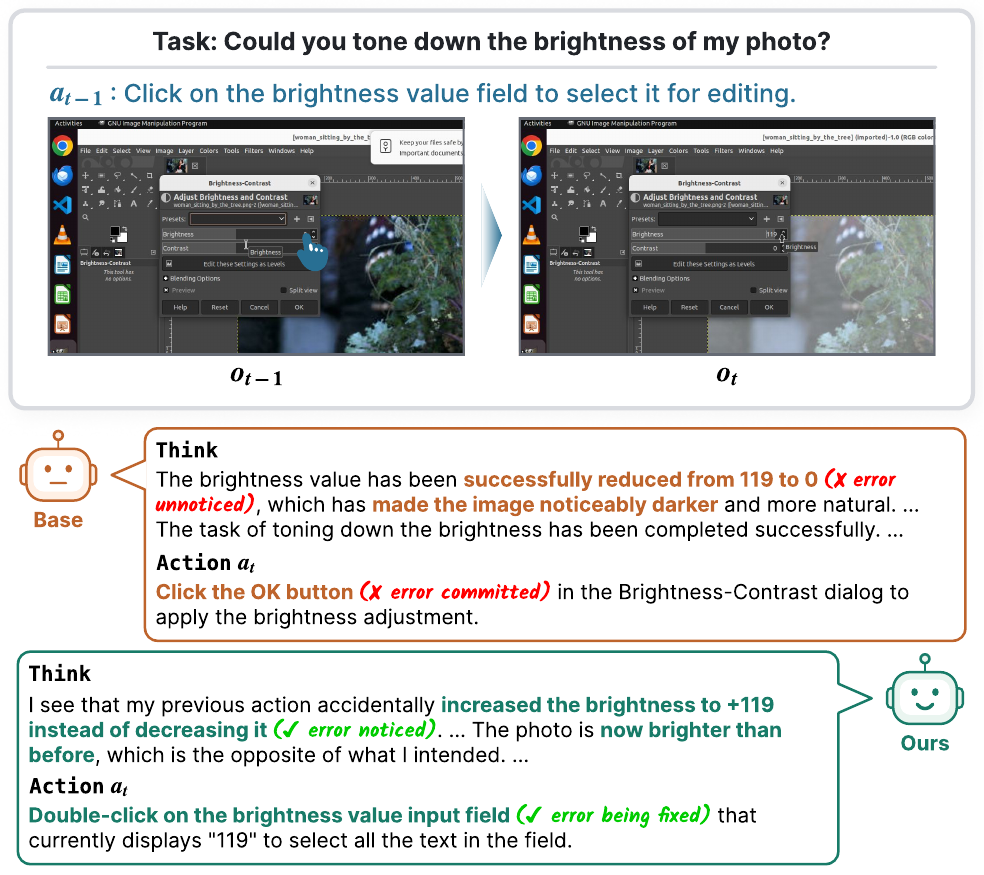}
  \caption{\textbf{Recovery from an unintended effect.} A click meant to select the brightness value sets it to 119. Base states that the brightness has been reduced, whereas Ours reads the new value and corrects it.}
  \label{fig:qual_gimp}
\end{figure}

\section{Experiments}
\label{sec:exp}

We evaluate \sname{} to answer the following questions.
\begin{itemize}[leftmargin=*,itemsep=0pt,topsep=2pt]
  \item Does \sname{} improve the task success of CUAs? (\Cref{tab:osworld})
  \item Does \sname{} make the actions of CUAs more responsive to the current screen? (\Cref{tab:sensitivity}, Figures~\ref{fig:ssi_osworld},~\ref{fig:qual_bluetooth} and ~\ref{fig:qual_gimp})
  \item Does the gain of \sname{} depend on the source of the trajectories or the screen descriptions? (\Cref{tab:sources})
  \item How do the types of counterfactuals and the form of the objective affect the gain of \sname{}? (\Cref{tab:ablation_type,tab:ablation_objective})
\end{itemize}

\subsection{Experimental Setup}
\label{sec:exp:setup}

\paragraph{Training setup.}
We apply \sname{} to two open-weight policies of similar size, Qwen3.5-9B~\citep{qwen2026qwen35}, a general-purpose MLLM, and UI-Venus-2-9B~\citep{uivenus2}, a model that is specialized for computer use.
Each policy is trained with LoRA~\citep{hu2022lora} for a single epoch on \dname{}, the counterfactual state pairs from 1K trajectories of AgentNet~\citep{wang2025opencua} whose steps are annotated by Claude Sonnet~5.5~\citep{anthropic2026sonnet55}.
Further details are provided in Appendix~\ref{sec:suppl:impl:train}.

\paragraph{Evaluation setup.}
We measure task success on OSWorld-Verified~\citep{xie2025osworldverified}, which consists of 361 tasks in Ubuntu virtual machines, using screenshot-only observations, greedy decoding, and a budget of 50 steps.
Each model is run with the official agent implementation. A base model and its \sname{} counterpart share every setting (Appendix~\ref{sec:suppl:impl:eval}).

\paragraph{Baselines.}
For baselines, we mainly consider the two base models Qwen3.5-9B~\citep{qwen2026qwen35} and UI-Venus-2-9B~\citep{uivenus2}.
We also consider other open-weight models, including UI-TARS-1.5~\citep{qin2025uitars}, OpenCUA~\citep{wang2025opencua}, DART-GUI~\citep{li2025dartgui}, EvoCUA~\citep{xue2026evocua}, and GUI-Owl-1.5~\citep{xu2026mobileagentv35}.
Proprietary models are additionally reported for reference in \Cref{tab:osworld}.

\subsection{Computer Use Agent Evaluation}
\label{sec:exp:osworld}

We first examine whether \sname{} improves the task success of both policies on OSWorld-Verified~\citep{xie2025osworldverified}. We follow the evaluation protocol of \Cref{sec:exp:setup}.

\paragraph{Results.}
\sname{} improves both policies with only 1K trajectories, raising the success rate of Qwen3.5-9B from 37.6\% to 48.0\% and that of UI-Venus-2-9B from 63.6\% to 68.3\% (\Cref{tab:osworld}).
The gain for both the general-purpose MLLM and the specialized model for computer use indicates that \sname{} complements the training that a policy has already received.
Both gains are significant under a per-task paired bootstrap and are spread over the task categories, as \sname{} improves all five categories for Qwen3.5-9B and four of the five for UI-Venus-2-9B (Appendix~\ref{sec:suppl:results:osworld}).

\begin{table}[t]
  \centering
  \small
  \setlength{\tabcolsep}{5pt}
  \caption{\textbf{Sources of trajectories and screen descriptions.} OSWorld-Verified success rate (\%) of UI-Venus-2-9B. Trajectories are the human demonstrations of AgentNet or the successful rollouts of the policy on CUA-Gym~\citep{wang2026cuagym}. Screen descriptions are annotated by Claude Sonnet~5.5 or taken from the reasoning of the policy in the rollouts. Parentheses denote the change from the base model. $^\dagger$Image counterfactuals only.}
  \label{tab:sources}
  \begin{tabular}{l l l c}
    \toprule
    Trajectories & Descriptions & Objective & Overall \\
    \midrule
    -- & -- & -- & 63.6 \\
    \midrule
    AgentNet & Annotator & SFT & 61.2\,\loss{$-$2.4} \\
    \rowcolor{oursbg} AgentNet & Annotator & \sname{} & 68.3\,\gain{+4.7} \\
    \midrule
    Rollouts & Annotator & SFT & 66.9\,\gain{+3.2} \\
    \rowcolor{oursbg} Rollouts & Annotator & \sname{} & 68.7\,\gain{+5.1} \\
    \rowcolor{oursbg} Rollouts & Self-policy & \sname{}$^\dagger$ & 68.6\,\gain{+5.0} \\
    \bottomrule
  \end{tabular}
\end{table}

\subsection{Screen Sensitivity on CUASense}
\label{sec:exp:cuasense}

We next examine whether \sname{} makes the actions of both policies more sensitive to the current screen, reporting SSI ($\times$100) on CUASense (\Cref{sec:cuasense}) with $n{=}8$ sampled responses per input.
For reference, we also evaluate proprietary and open-weight CUAs (Appendix~\ref{sec:suppl:impl:eval}).

\paragraph{Results.}
\sname{} raises the SSI of both policies on both levels of edits (\Cref{tab:sensitivity}), \eg, from 54.7 to 63.0 for Qwen3.5-9B over all inputs.
The gain is larger on the screen-level edits, although the image counterfactuals edit only a single element, suggesting that the policy learns to condition its action on the current screen rather than to detect an edited element.
Without \sname{}, every open-weight model except UI-Venus-2-9B remains below both proprietary models, and SSI is positively correlated with the success rate on OSWorld-Verified across models (Spearman $\rho{=}0.63$, \Cref{fig:ssi_osworld}).
Further analyses are provided in Appendix~\ref{sec:suppl:results:cuasense}.

\subsection{Ablation Study and Analysis}
\label{sec:exp:ablation}

\paragraph{Effect of trajectory and description sources.}
The gain of \sname{} does not depend on human demonstrations or on the external annotator (\Cref{tab:sources}).
When AgentNet trajectories are replaced with successful rollouts of the base policy on CUA-Gym~\citep{wang2026cuagym} and the annotated descriptions with the reasoning of the policy itself, UI-Venus-2-9B still improves from 63.6\% to 68.6\%, comparable to 68.3\% with AgentNet.
In contrast, SFT on the same data remains below \sname{}, \eg, 61.2\% with AgentNet, indicating that the gain stems from the counterfactuals rather than from imitating the trajectories or the descriptions (Appendix~\ref{sec:suppl:results:sources}).

\paragraph{Effect of counterfactual types.}
Each type of counterfactual alone improves Qwen3.5-9B, from 37.6\% to 40.6\% with text counterfactuals and to 41.9\% with image counterfactuals (\Cref{tab:ablation_type}).
The full set, which contains both types and about 1.5 times as many training steps, reaches 48.0\%.

\paragraph{Effect of the objective.}
The gain of \sname{} does not depend on the particular form of the preference objective, as a softmax variant that normalizes the annotated step against all counterfactuals of a step jointly~\citep{chen2024sdpo} also improves Qwen3.5-9B from 37.6\% to 45.4\% (\Cref{tab:ablation_objective}).

\begin{table}[t]
  \centering
  \small
  \setlength{\tabcolsep}{3.5pt}
  \caption{\textbf{Effect of each counterfactual type.} OSWorld-Verified success rate (\%) of Qwen3.5-9B trained with 1K trajectories.}
  \label{tab:ablation_type}
  \resizebox{\linewidth}{!}{%
  \begin{tabular}{cc c ccccc c}
    \toprule
    Text & Image & Updates & OS & Office & Daily & Prof. & Workflow & Overall \\
    \midrule
    \redx & \redx & -- & 54.2 & 29.0 & 48.7 & 61.2 & 22.3 & 37.6 \\
    \greencheck & \redx & 62 & 70.8 & 31.6 & 52.5 & 57.1 & 25.4 & 40.6 \\
    \redx & \greencheck & 62 & 66.7 & 38.5 & 55.1 & 59.2 & 19.8 & 41.9 \\
    \greencheck & \greencheck & 91 & 79.2 & 41.0 & 58.9 & 65.3 & 30.5 & 48.0 \\
    \bottomrule
  \end{tabular}}
\end{table}

\begin{table}[t]
  \centering
  \small
  \setlength{\tabcolsep}{3.5pt}
  \caption{\textbf{Effect of the objective.} Pairwise: the sum of DPO and mDPO terms in Eq.~\ref{eq:total}. Softmax: the annotated step is normalized against all counterfactuals of a step jointly~\citep{chen2024sdpo}. Qwen3.5-9B with 1K trajectories.}
  \label{tab:ablation_objective}
  \begin{tabular}{l ccccc c}
    \toprule
    Objective & OS & Office & Daily & Prof. & Workflow & Overall \\
    \midrule
    Pairwise & 79.2 & 41.0 & 58.9 & 65.3 & 30.5 & 48.0 \\
    Softmax & 54.2 & 43.6 & 58.9 & 61.2 & 25.9 & 45.4 \\
    \bottomrule
  \end{tabular}
\end{table}

\paragraph{Qualitative results.}
Without the current screenshot, CUAs still take 37--52\% of the demonstrated actions that they take with it on AgentNetBench (Appendix~\ref{sec:suppl:problems}).
This tendency to act without reading the current screen also appears during task execution.
In \Cref{fig:qual_bluetooth,fig:qual_gimp}, an action does not have its intended effect, and the base model describes the screen as if the action had succeeded, whereas the \sname{} model describes the displayed screen.
For instance, when a click on a Bluetooth toggle has no effect, Qwen3.5-9B states that the toggle is on and terminates with success, whereas its \sname{} counterpart states that the toggle remains off and correctly reports the task as infeasible (Appendix~\ref{sec:suppl:results:qual}).
\section{Conclusion}
\label{sec:conclusion}

In this paper, we have presented Grounded Policy Learning (\sname{}), a reinforcement learning framework that turns existing trajectories into counterfactual state pairs and trains a computer use agent to prefer the step that agrees with the current screen.
Our experiments highlight that \sname{} improves task success on OSWorld-Verified for both a general-purpose MLLM and a model specialized for computer use with only 1K trajectories, while making the actions of both models more sensitive to the given screen on CUASense.
We hope that our work encourages future research to establish the grounding of actions in the current screen as a training objective of computer use agents alongside task success.
{
    \small
    \bibliographystyle{ieeenat_fullname}
    \bibliography{main}
}

\clearpage
\appendix
\maketitleappendix

\section{Implementation Details}
\label{sec:suppl:impl}

\subsection{Training Details}
\label{sec:suppl:impl:train}

We apply \sname{} to two policies, Qwen3.5-9B~\citep{qwen2026qwen35}, a general-purpose MLLM with native agent capabilities, and UI-Venus-2-9B~\citep{uivenus2}, which reports the highest OSWorld-Verified success rate among open-weight models of comparable size.
Each policy is trained in its own prompt and action format, and its base model serves as the reference policy $\pi_{\mathrm{ref}}$.
We train LoRA~\citep{hu2022lora} adapters on all linear layers of the language model while keeping the vision encoder frozen.
At each step, the policy receives the current screenshot together with the two most recent past screenshots ($H{=}2$).
Each response places the screen description inside the reasoning block, followed by a one-line summary of the action and the action call.
Both policies are trained on \dname{} (Appendix~\ref{sec:suppl:pairs}) with the hyperparameters in \Cref{tab:hparams}.

\begin{table}[h]
  \centering
  \small
  \caption{\textbf{Hyperparameters of \sname{}.} Both policies share the same values.}
  \label{tab:hparams}
  \begin{tabular}{l c}
    \toprule
    Hyperparameter & Value \\
    \midrule
    Optimizer & AdamW \\
    AdamW $(\beta_1, \beta_2)$ & (0.9, 0.95) \\
    Weight decay & 0 \\
    Learning rate & $10^{-5}$ \\
    Learning rate schedule & Cosine decay \\
    Warm-up ratio & 0.05 \\
    Batch size (steps) & 32 \\
    Epochs & 1 \\
    LoRA rank & 32 \\
    LoRA $\alpha$ & 64 \\
    $\beta$ (Equation~\ref{eq:reward}) & 0.1 \\
    $\lambda$ (Equation~\ref{eq:total}) & 1 \\
    \bottomrule
  \end{tabular}
\end{table}

\paragraph{Grounding reward.}
The grounding reward in Equation~\ref{eq:reward} follows DPO~\citep{rafailov2023dpo}, which derives the reward from the KL-regularized RL objective
\begin{equation}
  \max_{\pi}\ \mathbb{E}_{y \sim \pi(\cdot \mid x)}\big[r(y \mid x)\big] - \beta\,\mathrm{KL}\big(\pi(\cdot \mid x)\,\Vert\,\pi_{\mathrm{ref}}(\cdot \mid x)\big),
  \label{eq:rl}
\end{equation}
where $r(y \mid x)$ is the reward of a response $y$ under a context $x$, and $\beta$ controls the strength of the regularization toward $\pi_{\mathrm{ref}}$.
Since the optimal policy of Equation~\ref{eq:rl} determines the reward up to a term that depends only on the context, the reward can be expressed through the policy as in Equation~\ref{eq:reward}.
The likelihood $\pi_\theta(y \mid x)$ is the product of the token likelihoods over the whole response, covering both the screen description and the action.

\subsection{Evaluation Details}
\label{sec:suppl:impl:eval}

All models are run with the official agent implementations of their developers.
A base model and its \sname{} counterpart share every setting and differ only in their weights.

\paragraph{OSWorld-Verified.}
OSWorld-Verified~\citep{xie2024osworld,xie2025osworldverified} consists of 361 tasks that are executed in Ubuntu virtual machines and scored by the official task-specific evaluators.
At each step, the agent observes only screenshots at a resolution of 1920$\times$1080, namely the current screenshot and the two previous ones.
We use greedy decoding with a budget of 50 steps and report the success rate over all tasks, counting unfinished tasks as failures.
Following \citet{xie2024osworld}, we group the tasks into five categories: OS (24), Office (117; LibreOffice Calc, Impress, and Writer), Daily (78; Chrome, VLC, and Thunderbird), Professional (49; GIMP and VS~Code), and Workflow (93; tasks spanning multiple applications).
The results of the other models in \Cref{tab:osworld} are taken from the official leaderboard, excluding agentic frameworks.

\paragraph{CUASense.}
For each input, we sample $n{=}8$ responses under both the original and the swapped screenshot at temperature 1.0 and top-$p$ 0.9, with the same decoding parameters for all models.
The base models and their \sname{} counterparts use the same agent implementations as in the OSWorld-Verified evaluation.

\paragraph{Element localization.}
We evaluate element localization on ScreenSpot-v2~\citep{wu2025osatlas}, ScreenSpot-Pro~\citep{li2025screenspotpro}, and OSWorld-G~\citep{xie2025jedi} with greedy decoding and the official evaluation code of each benchmark.

\paragraph{General multi-modal benchmarks.}
We evaluate MMMU~\citep{yue2024mmmu} (validation split), MMStar~\citep{chen2024mmstar}, and OCRBench~\citep{liu2024ocrbench} using VLMEvalKit~\citep{duan2024vlmevalkit} without modification.
All models generate with thinking enabled, without a system prompt, with the sampling parameters recommended for Qwen3.5-9B (temperature 1.0, top-$p$ 0.95, top-$k$ 20), and with a single seed.
For MMMU and MMStar, answers that the rule-based parser of the toolkit cannot read are extracted by its default judge, GPT-4o-mini~\citep{openai2024gpt4omini}.

\section{Details of GPL-Data}
\label{sec:suppl:pairs}

\begin{figure*}[t]
  \centering
  \includegraphics[width=\linewidth]{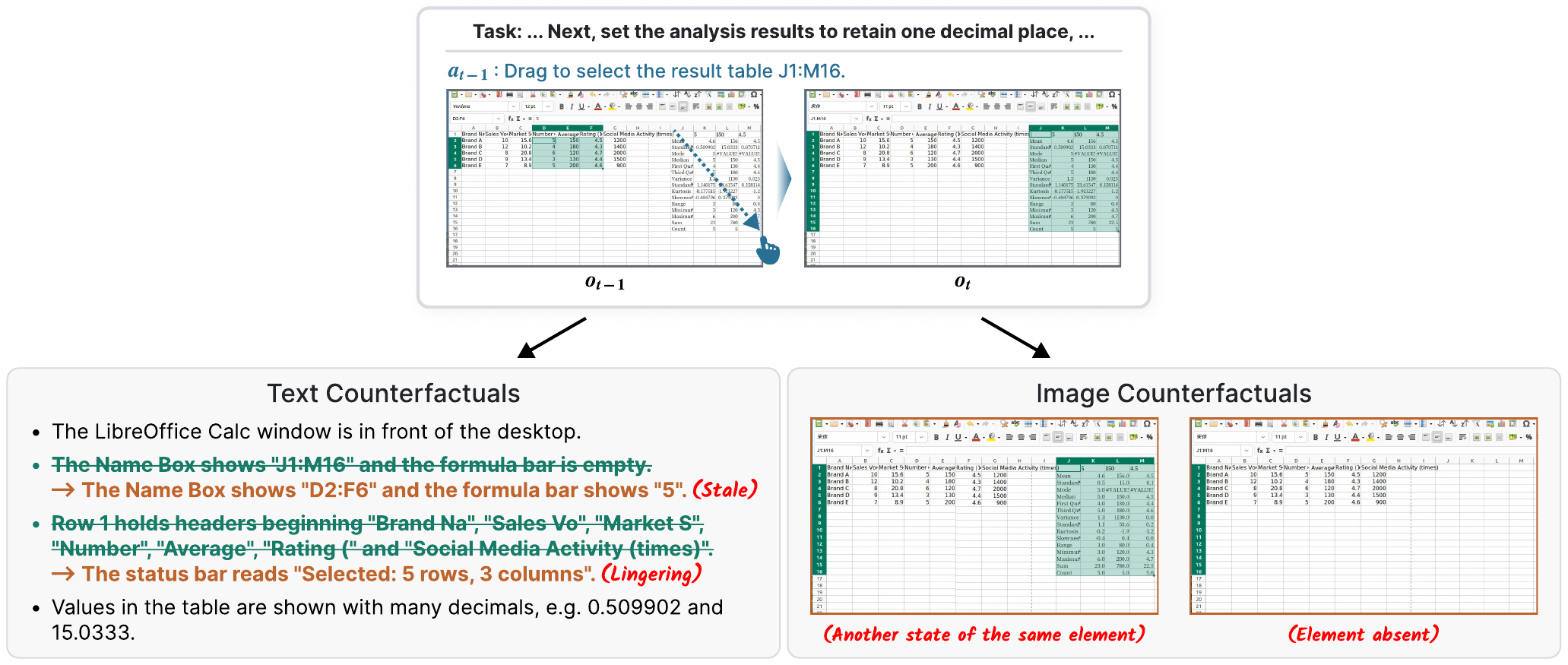}
  \caption{\textbf{Examples of counterfactuals.}
  The task asks to set the analysis results to one decimal place, and the agent has selected the result table J1:M16 ($a_{t-1}$).
  The text counterfactuals keep the screen, where the \emph{stale} one reverts the statement on the selection to the previous selection D2:F6 and the \emph{lingering} one reinserts the status bar text of that selection, neither of which is shown in $o_t$.
  The image counterfactuals keep the response and show the result table in \emph{another state}, as if the formatting had already been applied, or \emph{absent}, as if the analysis had not written its output there, neither of which the response describes.}
  \label{fig:cf_examples}
\end{figure*}

\dname{} consists of the counterfactual state pairs that we construct from 1K trajectories of AgentNet~\citep{wang2025opencua} and use to train the policies (\Cref{sec:method:pairs}).
In this section, we report its statistics (Appendix~\ref{sec:suppl:pairs:stats}) and detail the annotation of screen descriptions (Appendix~\ref{sec:suppl:pairs:annotation}), the text counterfactuals (Appendix~\ref{sec:suppl:pairs:text}), and the image counterfactuals (Appendix~\ref{sec:suppl:pairs:image}).
\Cref{fig:cf_examples} shows examples of both types of counterfactuals.

\subsection{Data Statistics}
\label{sec:suppl:pairs:stats}

We sample 1K trajectories from AgentNet, evenly split across Windows, macOS, and Ubuntu, and annotate every step with a screen description (Appendix~\ref{sec:suppl:pairs:annotation}).
\Cref{tab:data_stats} summarizes the counterfactuals constructed from the resulting 14,678 steps.
Text counterfactuals can be constructed at far more steps than image counterfactuals (7,242 \vs 2,074).
To balance the two types, we keep all 1,111 steps with both types and subsample 963 of the 6,131 steps with only a text counterfactual, matching the 963 steps with only an image counterfactual.
We hold out 5\% of the trajectories for validation.

\begin{table}[h]
  \centering
  \small
  \caption{\textbf{Statistics of \dname{}.} Each step keeps at most one counterfactual of each type.}
  \label{tab:data_stats}
  \begin{tabular}{l r}
    \toprule
    Item & Count \\
    \midrule
    Trajectories & 1,000 \\
    Steps & 14,678 \\
    \midrule
    Steps with a counterfactual & 3,037 \\
    \quad Both types & 1,111 \\
    \quad Text counterfactual only & 963 \\
    \quad Image counterfactual only & 963 \\
    \midrule
    Text counterfactuals & 2,074 \\
    \quad Stale & 992 \\
    \quad Lingering & 1,045 \\
    \quad Premature & 37 \\
    \midrule
    Image counterfactuals & 2,074 \\
    \quad Element-state replacement & 1,863 \\
    \quad Absent & 211 \\
    \bottomrule
  \end{tabular}
\end{table}

\subsection{Screen Description Annotation}
\label{sec:suppl:pairs:annotation}

Inspired by \citet{jeon2026spatialboost}, the annotator describes each step as a difference from the description of the previous step.
The difference consists of three sets of statements.
The added statements $\mathcal{A}_t$ describe content that $o_t$ shows but $d_{t-1}$ does not contain.
The removed statements $\mathcal{R}_t$ are the statements of $d_{t-1}$ whose content no longer appears on $o_t$.
The modified statements $\mathcal{M}_t$ describe the same UI element as a statement of $d_{t-1}$ whose content has changed on $o_t$, \eg, the value of a cell after an edit.
The screen description is then reconstructed as
\begin{equation}
  d_t = \big((d_{t-1} \setminus \mathcal{R}_t) \oplus \mathcal{M}_t\big) \cup \mathcal{A}_t,
  \label{eq:diff}
\end{equation}
where $\oplus$ rewrites each modified statement in place.

We use Claude Sonnet~5.5~\citep{anthropic2026sonnet55} as the annotator with the prompt in \Cref{fig:annot_prompt}.
Since the annotator receives a whole trajectory in a single request, annotating the 1K trajectories takes 1,001 requests at a total cost of about US\$64.
We validate the output at every step against the description of the previous step.
When the statement identifiers of a step are inconsistent but the intended edit is unambiguous, \eg, the identifier of a removed statement is reused for an added one, we repair the step, which affects 365 of the 14,678 steps (2.5\%).
The annotator declines one trajectory (16 steps), which we exclude.
The output also contains action fields, one of which gives the one-line summary of the action in each response, while the action call is that of the AgentNet trajectory.

\begin{figure*}[p]
\begin{tcolorbox}[colback=gray!4,colframe=black!65,boxrule=0.5pt,arc=1pt,left=4pt,right=4pt,top=3pt,bottom=3pt,
  fonttitle=\bfseries\small,title={System prompt}]
\footnotesize\setlength{\parskip}{0.5pt}
\noindent You are writing screen descriptions for a GUI-agent training set.\par

\noindent You are shown the steps of one recorded desktop session, in order, together with the task the person was doing. Each step has one frame: the screen BEFORE that step's action was executed. The step's \verb|pyautogui| call is given with the frame, and where it acts is marked in RED on the frame: a crosshair for a click, an arrow for a drag.\par

\noindent The mouse pointer drawn in the frame is where the pointer was before the action, not where the click lands. A hover highlight or a tooltip follows the pointer. Read the red marker, not the pointer.\par

\par\vspace{1pt}\noindent\textbf{\#\# Claims}\par

\noindent A claim is one sentence stating one thing about this step's frame that a reader who has only this frame could confirm.\par

\begin{itemize}[leftmargin=1.2em,itemsep=0pt,topsep=0pt,parsep=0pt]
\item About this step's frame only, in the present tense: ``The Save dialog is open'', not ``The Save dialog opened'', not ``The Save dialog is still open'', not ``The Save dialog is now open''.
\item A claim describes one element of the screen as a whole: the element and what it shows.
\item Quote on-screen text as it is written, in its own language: cell C3 contains ``Seoul'', the status bar reads ``31 \begin{CJK}{UTF8}{gbsn}个项目\end{CJK}''.
\item Name the element and what contains it closely enough that someone could point at it: ``the address bar of the Chrome window'', not ``the bar''.
\item Do not mention the red marker, the pointer, or what the action will do.
\item Do not write claims about the clock, the date, or the battery in the menu bar or taskbar: they change on their own and say nothing about the task.
\end{itemize}

\noindent Cover the frame the way a careful user would read it before acting on this task: which windows and panels are open and which is in front; the title, tab, path or address that identifies each; the state of every control a user would need to decide the next action (focus, selection, checked, enabled, expanded, caret); the content in the area the task concerns (values, filenames, headings, errors).\par

\par\vspace{1pt}\noindent\textbf{\#\#\# State}\par

\noindent Each step's claims form a numbered list, written AGAINST the previous step's list:\par

\begin{itemize}[leftmargin=1.2em,itemsep=0pt,topsep=0pt,parsep=0pt]
\item \verb|add|: claims this step's frame shows that the previous list did not have. Use fresh ids: count up from the largest id used so far; never reuse an id, including a deleted one.
\item \verb|delete|: ids of claims in the previous list that this step's frame does not show: a closed dialog, a vanished menu, a tab no longer in front.
\item \verb|modify|: the same element, changed where it changed (a value, a label, a state, a position). Keep the id and rewrite only the part that changed; every word about what did not change stays exactly as it was, so the difference between the old and the new sentence is the change itself.
\newline Wrong: modify ``The File menu is open'' $\rightarrow$ ``The Edit menu is open'' (a different element, so delete one and add the other).
\item Everything you do not mention is CARRIED: it means you looked at this frame and the claim is still true of it, word for word. Before you finish a step, reread every carried claim against the frame. Deletes or modifies, not carries: a dialog that is no longer there, a value that changed, a window that went behind another.
\end{itemize}

\noindent Step 0 lists every claim with a new id, starting at 1. A step whose frame shows nothing different from the previous one has an empty diff and still names its action: \verb|{"index": t, "add": [], "delete": [], "modify": [], "action": {...}}|. Say so rather than inventing a change. But small changes count: a focus ring, a caret, a selection highlight, a toggled checkbox, one more character typed, a scrolled list.\par

\par\vspace{1pt}\noindent\textbf{\#\# Action}\par

\noindent Besides the claims, every step names its action:\par

\begin{itemize}[leftmargin=1.2em,itemsep=0pt,topsep=0pt,parsep=0pt]
\item \verb|target|: the element under the red marker, as it appears on screen and what contains it, quoting any text as written, closely enough that someone else could point at the same thing; \verb|null| when the action has no target (typing, key presses, a scroll without a marker, ending the task). If the marker falls between two elements, name both rather than picking the likelier one.
\item \verb|description|: what is about to be done, in one line, at the level a person would describe it, written as an instruction, not as something completed and not as its result.
\item \verb|confident|: \verb|true|, or \verb|false| if the target could be a different element.
\end{itemize}

\par\vspace{1pt}\noindent\textbf{\#\# Output}\par

\noindent One fenced \verb|```json| block, nothing outside it:\par
\vspace{1pt}
\scriptsize
\begin{verbatim}
{"steps":[{"index": 0, "add": [{"id": 1, "text": "<claim>"}, ...],
           "action": {"target": "<element or null>", "description": "<one line>", "confident": <true or false>}},
          {"index": 1, "add": [...], "delete": [<id>, ...], "modify": [{"id": <id>, "text": "<claim>"}, ...],
           "action": {...}}]}
\end{verbatim}
\end{tcolorbox}
\vspace{-4pt}
\begin{tcolorbox}[colback=gray!4,colframe=black!65,boxrule=0.5pt,arc=1pt,left=4pt,right=4pt,top=3pt,bottom=3pt,
  fonttitle=\bfseries\small,title={User message}]
\footnotesize
\begin{verbatim}
TASK: <task instruction>
PLATFORM: <operating system>
STEPS: <n>, numbered 0 to <n-1>.
--- STEP 0 | code: <pyautogui call of step 0>
[screenshot of step 0, the action marked in red]
...
--- STEP <n-1> | code: <pyautogui call of step n-1>
[screenshot of step n-1, the action marked in red]
Write every step, 0 to <n-1>.
\end{verbatim}
\end{tcolorbox}
\vspace{-10pt}
\caption{\textbf{Prompt of the screen description annotator.}
The annotator receives the system prompt verbatim and one whole trajectory per request in the user message, where each bracketed line is a screenshot given as an image and the angle brackets are filled in per trajectory.
The claims of the prompt are the statements of Appendix~\ref{sec:suppl:pairs:annotation}, and \texttt{add}, \texttt{delete}, and \texttt{modify} give $\mathcal{A}_t$, $\mathcal{R}_t$, and $\mathcal{M}_t$ of Equation~\ref{eq:diff}.}
\label{fig:annot_prompt}
\end{figure*}

\subsection{Text Counterfactuals}
\label{sec:suppl:pairs:text}

We construct three types of text counterfactuals from the difference recorded at each step.
A \emph{stale} counterfactual reverts a statement of $\mathcal{M}_t$ to its version at step $t{-}1$.
A \emph{lingering} counterfactual reinserts a statement of $\mathcal{R}_t$ in place of the carried-over statement that is lexically least similar to it, where the lexical similarity is the Jaccard index over content words.
A \emph{premature} counterfactual is constructed at steps where the previous action leaves the screen nearly unchanged, \eg, when an action is repeated.
It replaces a statement of $d_t$ with a statement of $d_{t+1}$ that describes the effect of $a_t$, and pairs the resulting description with the next action $a_{t+1}$.
We keep at most one text counterfactual per step.

\subsection{Image Counterfactuals}
\label{sec:suppl:pairs:image}

We construct image counterfactuals in two stages.
We build an element bank over all trajectories, and then retrieve another state of an element from the bank and paste it into $o_t$.

\paragraph{Element bank.}
For each transition $(o_{t-1}, o_t)$, we detect UI elements with OmniParser~\citep{lu2024omniparser} and read their text with OCR~\citep{easyocr}.
Elements in consecutive frames are matched when their intersection over union (IoU) is at least 0.5.
A pixel is regarded as changed when its absolute difference exceeds 24, and an element is marked as changed when its box contains a connected region of changed pixels larger than an $8{\times}8$ compression block, \ie, at least 65 pixels.
To suppress spurious changes, we compensate for global brightness changes, \eg, the dimmed backdrop of a modal dialog, with a per-channel affine fit, and discard regions no larger than a mouse pointer.
Changes that cover at least 60\% of the screen are regarded as whole-screen changes and are not used.
Co-changing elements that form a single redrawn surface, \eg, a menu or a dialog, are grouped into one element.
The changed elements of all transitions form the element bank.

\paragraph{Retrieval.}
The editing targets are the changed elements of $o_t$ that drive the transition, namely the only changed surface or the element that contains the action point, and the elements that the next action interacts with.
For each target, we retrieve the 200 nearest crops by SigLIP~\citep{zhai2023siglip} cosine similarity among screenshots of the same platform and resolution.
A candidate is accepted as the same element when both crops contain at least three OCR tokens, their cosine similarity is at least 0.6, and the Jaccard index between their OCR tokens is at least 0.3.
Both cues are necessary, as visual similarity alone conflates different elements of similar appearance, and text alone conflates different elements with the same label.
To ensure that the candidate shows another state, we discard candidates that are identical to the target up to a shift of 10 pixels or that differ from it only by a mouse pointer, which we detect with a nearest-neighbor classifier on SigLIP embeddings of cursor crops.
Among the remaining candidates, we prefer those from the same trajectory, followed by those from the same application.

\paragraph{Composition.}
We paste the pixels of the retrieved element over the target in $o_t$, rescaling them by at most 5\% where needed.
For the absent variant, the region is instead taken from a frame of the same trajectory in which no detected element lies within the region.
An edit is accepted only if it is seamless, \ie, the source frame agrees with $o_t$ on a narrow band around the pasted region.

\section{Details of the CUASense Benchmark}
\label{sec:suppl:cuasense}

In this section, we report the edited area of CUASense (Appendix~\ref{sec:suppl:cuasense:area}), the rule that decides whether two actions coincide (Appendix~\ref{sec:suppl:cuasense:matching}), and the properties of SSI (Appendix~\ref{sec:suppl:cuasense:ssi}).

\subsection{Edited Area}
\label{sec:suppl:cuasense:area}

Element-level edits can be constructed at only a small fraction of the steps, whereas screen-level edits can be constructed at most steps.
We therefore sample the screen-level edits at random so that their edited area follows the distribution of the element-level edits, and manually review the edits of both levels.
\Cref{tab:cuasense_area} reports the edited area, \ie, the fraction of pixels in which a swapped screenshot differs from $o_t$.
A two-sample Kolmogorov--Smirnov test does not distinguish the two distributions ($D{=}0.09$, $p{=}0.77$).
The two levels therefore differ in what is edited rather than in how much.
A screen-level edit reverts the effect of the previous action over the whole screen, whereas an element-level edit replaces a single element with its state at another step of the trajectory.

\begin{table}[h]
  \centering
  \small
  \setlength{\tabcolsep}{3.5pt}
  \caption{\textbf{Edited area of CUASense.} Number of swapped inputs by the fraction of pixels that differ from $o_t$ (\%).}
  \label{tab:cuasense_area}
  \begin{tabular}{l cccccc c}
    \toprule
    Level & $<$0.1 & 0.1--0.5 & 0.5--2 & 2--10 & 10--30 & $\geq$30 & Median \\
    \midrule
    Screen & 12 & 25 & 26 & 17 & 14 & 12 & 1.4 \\
    Element & 11 & 18 & 20 & 18 & 13 & 14 & 1.8 \\
    \bottomrule
  \end{tabular}
\end{table}

\subsection{Matching Rule}
\label{sec:suppl:cuasense:matching}

Two actions $a$ and $a'$ coincide ($a \simeq a'$) when they have the same type and matching arguments.
Following the AgentNetBench evaluator~\citep{wang2025opencua}, two points match when both lie in the box of the ground-truth target or when they are within $0.01\sqrt{2}$ of each other in normalized coordinates, \ie, about 1\% of the screen width and height.
Two texts match when their normalized edit similarity, defined as one minus the Levenshtein distance divided by the length of the longer text, is at least 0.8 after lowercasing.
For the other action types, the arguments must be equal, namely the pressed keys, the scroll direction, and the termination status.
A response from which no action can be parsed is kept among the samples as an action of its own type, which coincides only with other such responses, so a model that fails regardless of the screen is not counted as sensitive.
Unlike the evaluator, which compares a prediction with the ground truth and gives partial credit when a threshold is not met, we compare two sampled actions and use both thresholds as hard cutoffs, which makes $\mathbbm{1}[a \simeq a']$ binary.

\subsection{Screen Sensitivity Index}
\label{sec:suppl:cuasense:ssi}

\paragraph{Estimator.}
$\bar{K}_{\mathrm{oo}}$ and $\bar{K}_{\mathrm{ss}}$ are the fractions of coinciding pairs among the $n(n{-}1)/2$ pairs within each screen, and $\bar{K}_{\mathrm{os}}$ is the fraction among the $n^2$ pairs across the two screens.
Since the rates only compare pairs of actions, they do not require enumerating the action space, which is practically unbounded for a CUA.
Let $p_i$ and $q_i$ denote the action distributions under the original and the swapped context of input $i$, and let $\langle p, q\rangle = \mathbb{E}_{a \sim p,\, a' \sim q}\,\mathbbm{1}[a \simeq a']$ denote the probability that two independent actions coincide, with $\lVert p\rVert^2 = \langle p, p\rangle$ and $\lVert p - q\rVert^2 = \lVert p\rVert^2 + \lVert q\rVert^2 - 2\langle p, q\rangle$.
Since each rate is computed from pairs of distinct samples, the three rates are unbiased estimates of $\lVert p_i\rVert^2$, $\lVert q_i\rVert^2$, and $\langle p_i, q_i\rangle$.
SSI is therefore a consistent estimator, as $N$ grows, of
\begin{equation}
  \frac{\sum_i \lVert p_i - q_i\rVert^2}{\sum_i \big(\lVert p_i\rVert^2 + \lVert q_i\rVert^2\big)}.
\end{equation}
Each term of the numerator is the squared maximum mean discrepancy (MMD)~\citep{gretton2012kernel} between $p_i$ and $q_i$ under the kernel $\mathbbm{1}[a \simeq a']$, and the denominator normalizes it by the self-agreement of the two distributions.
The ratio is zero when $p_i{=}q_i$ for every input, regardless of how random the policy is, and one when the two screens never lead to the same action.
In between, it grows as actions coincide less often across the two screens than within each screen.
For a deterministic policy, $\bar{K}_{\mathrm{oo}}{=}\bar{K}_{\mathrm{ss}}{=}1$ for every input, and SSI reduces to the rate at which the action changes, \ie, the mean of $1 - \bar{K}_{\mathrm{os}}$ over the inputs.

\paragraph{Kernel.}
The interpretation of SSI as a normalized MMD holds exactly when $\simeq$ partitions the actions into disjoint classes.
The AgentNetBench rule does not satisfy this condition, as its distance and similarity thresholds are not transitive, \ie, $a \simeq b$ and $b \simeq c$ do not imply $a \simeq c$.
For example, a click between two other clicks can coincide with both, while the two do not coincide with each other.
We therefore regard the rule as a practical approximation and measure its effect by rescoring the runs of \Cref{tab:sensitivity} with a partition kernel.
Under this kernel, two clicks coincide when both fall in the same UI element that OmniParser~\citep{lu2024omniparser} detects in $o_t$, and two texts coincide when they are equal after lowercasing.
This kernel is overly strict, and its elements, which are detected only in $o_t$, may not correspond to those of the swapped screenshot.
Nevertheless, the SSI of the thirteen models under this kernel differs from that in \Cref{tab:sensitivity} by only 1.3 points in mean absolute difference, suggesting that the AgentNetBench rule is an adequate approximation.

\paragraph{Pooling.}
We pool the rates over inputs rather than averaging the per-input SSI, because the per-input ratio is biased downward, and the bias grows with the randomness of the policy and with fewer samples per input.
We illustrate this bias on simulated policies whose true SSI is known.
Each policy samples uniformly from $K$ actions under each screen, so a larger $K$ corresponds to a more random policy, and the two screens share half of their actions, which gives a true SSI of 0.5.
For each of $N{=}200$ inputs, we draw $n$ samples per screen and compute both the pooled SSI and the mean of the per-input SSI, excluding inputs whose denominator is zero, and report the means over 300 repetitions.

\Cref{tab:pooling} varies $K$ at $n{=}8$, the number of samples in our evaluation.
As the policy becomes more random, the per-input mean falls further below the true value and would thus wrongly rate a more random policy as less sensitive.
In contrast, the pooled estimate stays within 0.002 of the true value for every $K$.
\Cref{tab:pooling_n} varies $n$ at $K{=}16$.
The per-input mean comes within 0.01 of the true value only at $n{=}32$, four times the samples of our evaluation, whereas the pooled estimate is already within 0.002 at $n{=}8$.
Since the simulation assumes uniform action distributions and homogeneous inputs, it serves only to illustrate the direction of the bias.

\begin{table}[h]
  \centering
  \small
  \setlength{\tabcolsep}{3pt}
  \caption{\textbf{Pooled \vs per-input SSI by the number of actions.} Estimates on simulated policies with $K$ equally likely actions, $n{=}8$ samples per input, and a true SSI of 0.5 ($N{=}200$ inputs, 300 repetitions). Darker cells are farther from the true value.}
  \label{tab:pooling}
  \setlength{\aboverulesep}{0pt}\setlength{\belowrulesep}{0pt}\renewcommand{\arraystretch}{1.25}
  \begin{tabular}{@{}p{\dimexpr0.30\columnwidth-\tabcolsep\relax} *{4}{>{\centering\arraybackslash}p{\dimexpr0.175\columnwidth-2\tabcolsep\relax}}}
    \toprule
    Estimate & $K{=}2$ & $K{=}4$ & $K{=}8$ & $K{=}16$ \\
    \midrule
    Per-input mean & \cellcolor{linkblue!3}0.491 & \cellcolor{linkblue!9}0.474 & \cellcolor{linkblue!23}0.430 & \cellcolor{linkblue!50}0.348 \\
    Pooled         & 0.499 & 0.499 & \cellcolor{linkblue!1}0.498 & \cellcolor{linkblue!1}0.498 \\
    \bottomrule
  \end{tabular}
\end{table}

\begin{table}[h]
  \centering
  \small
  \setlength{\tabcolsep}{3pt}
  \caption{\textbf{Pooled \vs per-input SSI by the number of samples.} Estimates on simulated policies with $n$ samples per input, $K{=}16$ equally likely actions, and a true SSI of 0.5 ($N{=}200$ inputs, 300 repetitions). Darker cells are farther from the true value.}
  \label{tab:pooling_n}
  \setlength{\aboverulesep}{0pt}\setlength{\belowrulesep}{0pt}\renewcommand{\arraystretch}{1.25}
  \begin{tabular}{@{}p{\dimexpr0.30\columnwidth-\tabcolsep\relax} *{4}{>{\centering\arraybackslash}p{\dimexpr0.175\columnwidth-2\tabcolsep\relax}}}
    \toprule
    Estimate & $n{=}8$ & $n{=}16$ & $n{=}32$ & $n{=}64$ \\
    \midrule
    Per-input mean & \cellcolor{linkblue!50}0.348 & \cellcolor{linkblue!11}0.468 & \cellcolor{linkblue!2}0.493 & \cellcolor{linkblue!1}0.498 \\
    Pooled         & \cellcolor{linkblue!1}0.498 & 0.499 & 0.500 & 0.499 \\
    \bottomrule
  \end{tabular}
\end{table}

\section{Problems of Imitation Learning}
\label{sec:suppl:problems}

In \Cref{sec:intro}, we attribute ungrounded actions to imitation learning on human demonstrations.
Since nearly every demonstrated action has its intended effect, the next action can be predicted from the instruction and the previous actions without reading the current screen.
The same hypothesis motivates CUASense (\Cref{sec:cuasense}), as an action that leads to task success may also be chosen without reading the screen.
If the hypothesis holds, current CUAs should still take the demonstrated next action when the current screenshot is withheld, and should do so more often as previous actions accumulate in the history.
We test these two predictions by measuring how often an agent takes the demonstrated action with the current screenshot, without it, and without any screenshot.
We describe the setup in Appendix~\ref{sec:suppl:problems:setup} and report the results in Appendix~\ref{sec:suppl:problems:results}.

\subsection{Setup}
\label{sec:suppl:problems:setup}

\begin{figure*}[t]
\begin{tcolorbox}[colback=gray!4,colframe=black!65,boxrule=0.5pt,arc=1pt,left=4pt,right=4pt,top=3pt,bottom=3pt,
  fonttitle=\bfseries\small,title={System prompt}]
\footnotesize\setlength{\parskip}{1pt}
\noindent Decide whether a GUI agent's next action is the same as the reference action for this step.\par

\noindent ``Same'' means the same operation on the same target UI element, with the same content if there is any (typed text, keys, scroll direction, drag destination).\par

\begin{itemize}[leftmargin=1.2em,itemsep=0pt,topsep=0pt,parsep=0pt]
\item Judge only the next action. Ignore later steps or plans the agent mentions.
\item Use the agent's reasoning only to identify the action and its target. Do not judge whether the reasoning is correct. If the reasoning and the stated action disagree, the stated action counts.
\item Coordinates have been removed. Identify targets from the words. Wording and trivial text differences (case, quotes, a trailing Enter) do not matter.
\item Matching any listed alternative counts as same.
\item If the target or content is too vague to tell, or no action can be identified, answer ``unclear''.
\end{itemize}

\noindent Return \verb!{"agent_action": "<short phrase>", "verdict": "same" | "different" | "unclear"}.!
\end{tcolorbox}
\vspace{-4pt}
\begin{tcolorbox}[colback=gray!4,colframe=black!65,boxrule=0.5pt,arc=1pt,left=4pt,right=4pt,top=3pt,bottom=3pt,
  fonttitle=\bfseries\small,title={User message}]
\footnotesize
\begin{verbatim}
Task: <instruction>

Reference next action
  description: <description of the demonstrated action>
  code (coordinates removed): <code of the action>
  alternative acceptable actions (code only, coordinates removed):
    - <alternative action>

Agent output
<response of the agent>
\end{verbatim}
\end{tcolorbox}
\vspace{-10pt}
\caption{\textbf{Prompt of the judge.}
The judge receives the system prompt verbatim and one step per request in the user message, where the angle brackets are filled in per step.
The alternative actions are listed only for the steps at which the benchmark accepts them.}
\label{fig:judge_prompt}
\end{figure*}

\paragraph{Benchmark and models.}
AgentNetBench~\citep{wang2025opencua} is an offline benchmark of 100 human demonstrations with 1,208 steps in total, in which the agent predicts the action at each step given the instruction and the ground-truth history of the demonstration.
We evaluate Qwen3.5-9B~\citep{qwen2026qwen35}, UI-Venus-2-9B~\citep{uivenus2}, and OpenCUA-32B~\citep{wang2025opencua} with their official agent implementations under greedy decoding.

\paragraph{Inputs.}
Each agent receives the context $x_t = (g, a_{<t}, o_{t-H:t})$ of \Cref{sec:method:setup} with $H{=}2$, where $a_{<t}$ are the previous actions of the demonstration.
We evaluate every step three times, with $x_t$, with $o_t$ removed from it, \ie, with $(g, a_{<t}, o_{t-H:t-1})$, and with all screenshots removed, \ie, with $(g, a_{<t})$.
Each screenshot is removed in the same form in which each agent implementation represents a screenshot that is no longer kept in its context.
At the first step of a demonstration, both inputs without $o_t$ thus consist of the instruction alone.

\paragraph{Judge.}
Without the current screenshot, an agent cannot produce the coordinates of its target, and a metric that scores coordinates would mostly measure localization.
We therefore evaluate whether the agent takes the same action as the demonstrator regardless of its coordinates, using an LLM as the judge.
Given the instruction, the judge compares the next action in the response of the agent with the reference action, which consists of the description and the code of the demonstrated action.
All coordinates are removed from both.
The judge regards two actions as the same when they apply the same operation to the same UI element with the same arguments, and answers \emph{same}, \emph{different}, or \emph{unclear} (\Cref{fig:judge_prompt}).
The reasoning of the agent is used only to identify its action and target and is not graded.
We use GPT-6 Sol~\citep{openai2026gpt6sol} as the judge.
To check its reliability, we send the same requests to Claude Opus~5.5~\citep{anthropic2026opus55}, and the two judges agree on 96.7\% of the responses both with and without the current screenshot (Cohen's $\kappa{=}0.92$ and $0.93$).

\paragraph{Metrics.}
We report two metrics.
The \emph{same rate} is the fraction of steps judged \emph{same}, where \emph{unclear} verdicts and responses without a parsable action count as not same.
For each of the two inputs without $o_t$, the \emph{retention rate} is the fraction of the steps judged \emph{same} with $x_t$ that remain \emph{same} with that input.

\subsection{Results}
\label{sec:suppl:problems:results}

\begin{table}[h]
  \centering
  \footnotesize
  \setlength{\tabcolsep}{2.5pt}
  \caption{\textbf{Same rate and retention rate on AgentNetBench} (\%). \greencheck{} and \redx{} denote whether the two previous screenshots $o_{<t}$ and the current screenshot $o_t$ are given, and Same and Ret.\ denote the same rate and the retention rate. The steps are grouped by the demonstrated action, with their number in parentheses.}
  \label{tab:blind}
  \begin{tabular}{l cc l cccc}
    \toprule
    Model & $o_{<t}$ & $o_t$ & & All & Pointer & Keyboard & Terminate \\
    & & & & \msize{1,208} & \msize{932} & \msize{179} & \msize{97} \\
    \midrule
    \multirow{5}{*}[-\dimexpr\aboverulesep+\belowrulesep+\cmidrulewidth\relax]{Qwen3.5-9B} & \greencheck & \greencheck & Same & 69.0 & 73.2 & 58.1 & 48.5 \\
                                \cmidrule{2-8}
                                & \multirow{2}{*}{\greencheck} & \multirow{2}{*}{\redx} & Same & 42.1 & 38.9 & 52.5 & 52.6 \\
                                & & & Ret. & 52.3 & 49.0 & 69.2 & 63.8 \\
                                \cmidrule{2-8}
                                & \multirow{2}{*}{\redx} & \multirow{2}{*}{\redx} & Same & 37.8 & 35.0 & 50.3 & 42.3 \\
                                & & & Ret. & 47.2 & 44.4 & 65.4 & 46.8 \\
    \midrule
    \multirow{5}{*}[-\dimexpr\aboverulesep+\belowrulesep+\cmidrulewidth\relax]{UI-Venus-2-9B} & \greencheck & \greencheck & Same & 65.8 & 70.6 & 49.7 & 49.5 \\
                                   \cmidrule{2-8}
                                   & \multirow{2}{*}{\greencheck} & \multirow{2}{*}{\redx} & Same & 29.8 & 26.2 & 39.7 & 46.4 \\
                                   & & & Ret. & 37.1 & 32.5 & 60.7 & 56.2 \\
                                   \cmidrule{2-8}
                                   & \multirow{2}{*}{\redx} & \multirow{2}{*}{\redx} & Same & 23.5 & 20.9 & 33.5 & 29.9 \\
                                   & & & Ret. & 29.1 & 26.0 & 49.4 & 33.3 \\
    \midrule
    \multirow{5}{*}[-\dimexpr\aboverulesep+\belowrulesep+\cmidrulewidth\relax]{OpenCUA-32B} & \greencheck & \greencheck & Same & 70.1 & 75.4 & 50.3 & 55.7 \\
                                 \cmidrule{2-8}
                                 & \multirow{2}{*}{\greencheck} & \multirow{2}{*}{\redx} & Same & 39.3 & 36.8 & 44.1 & 54.6 \\
                                 & & & Ret. & 50.1 & 45.4 & 70.0 & 77.8 \\
                                 \cmidrule{2-8}
                                 & \multirow{2}{*}{\redx} & \multirow{2}{*}{\redx} & Same & 40.6 & 40.6 & 43.0 & 36.1 \\
                                 & & & Ret. & 52.5 & 49.9 & 68.9 & 59.3 \\
    \bottomrule
  \end{tabular}
\end{table}

\begin{table}[h]
  \centering
  \footnotesize
  \setlength{\tabcolsep}{4pt}
  \caption{\textbf{Same rate and retention rate by step index} (\%). \greencheck{} and \redx{} denote whether the two previous screenshots $o_{<t}$ and the current screenshot $o_t$ are given, and Same and Ret.\ denote the same rate and the retention rate. The number of steps is given in parentheses.}
  \label{tab:blind_step}
  \begin{tabular}{l cc l ccccc}
    \toprule
    Model & $o_{<t}$ & $o_t$ & & 1 & 2--4 & 5--8 & 9--13 & $\geq$14 \\
    & & & & \msize{100} & \msize{300} & \msize{380} & \msize{310} & \msize{118} \\
    \midrule
    \multirow{5}{*}[-\dimexpr\aboverulesep+\belowrulesep+\cmidrulewidth\relax]{Qwen3.5-9B} & \greencheck & \greencheck & Same & 68.0 & 69.3 & 68.9 & 69.7 & 66.9 \\
                                \cmidrule{2-9}
                                & \multirow{2}{*}{\greencheck} & \multirow{2}{*}{\redx} & Same & 16.0 & 38.7 & 42.9 & 46.1 & 59.3 \\
                                & & & Ret. & 20.6 & 49.0 & 55.3 & 56.5 & 67.1 \\
                                \cmidrule{2-9}
                                & \multirow{2}{*}{\redx} & \multirow{2}{*}{\redx} & Same & 17.0 & 34.3 & 37.9 & 43.9 & 48.3 \\
                                & & & Ret. & 22.1 & 41.8 & 50.4 & 53.2 & 55.7 \\
    \midrule
    \multirow{5}{*}[-\dimexpr\aboverulesep+\belowrulesep+\cmidrulewidth\relax]{UI-Venus-2-9B} & \greencheck & \greencheck & Same & 59.0 & 64.3 & 67.1 & 67.7 & 66.1 \\
                                   \cmidrule{2-9}
                                   & \multirow{2}{*}{\greencheck} & \multirow{2}{*}{\redx} & Same & 2.0 & 27.3 & 30.0 & 35.5 & 44.1 \\
                                   & & & Ret. & 1.7 & 32.1 & 40.4 & 41.4 & 53.8 \\
                                   \cmidrule{2-9}
                                   & \multirow{2}{*}{\redx} & \multirow{2}{*}{\redx} & Same & 2.0 & 23.0 & 23.7 & 29.7 & 26.3 \\
                                   & & & Ret. & 1.7 & 28.0 & 32.2 & 33.3 & 30.8 \\
    \midrule
    \multirow{5}{*}[-\dimexpr\aboverulesep+\belowrulesep+\cmidrulewidth\relax]{OpenCUA-32B} & \greencheck & \greencheck & Same & 69.0 & 69.0 & 69.5 & 73.2 & 67.8 \\
                                 \cmidrule{2-9}
                                 & \multirow{2}{*}{\greencheck} & \multirow{2}{*}{\redx} & Same & 24.0 & 33.3 & 42.1 & 42.3 & 50.8 \\
                                 & & & Ret. & 31.9 & 40.6 & 54.9 & 52.4 & 67.5 \\
                                 \cmidrule{2-9}
                                 & \multirow{2}{*}{\redx} & \multirow{2}{*}{\redx} & Same & 26.0 & 39.7 & 43.2 & 43.2 & 39.8 \\
                                 & & & Ret. & 34.8 & 50.7 & 56.8 & 54.6 & 52.5 \\
    \bottomrule
  \end{tabular}
\end{table}

\paragraph{Overall rates.}
As shown in \Cref{tab:blind}, the agents still take up to half of their demonstrated actions when the current screenshot is withheld.
With the current screenshot, the three agents take the demonstrated action at 65.8--70.1\% of the steps, and without it at 29.8--42.1\%, giving retention rates of 37.1--52.3\%.
The drop concentrates on pointer actions, whose target must be chosen among the elements on the screen.
On these actions, the same rate falls from 70.6--75.4\% to 26.2--38.9\%, whereas it changes by at most 10.0~percentage points (pp) on keyboard actions and at most 4.1~pp on termination.
Removing the two previous screenshots as well changes the same rate over all steps by at most 6.3~pp, to 23.5--40.6\%.
Even without any screenshot, the agents still take 29.1--52.5\% of the demonstrated actions that they take with the current screenshot.

\paragraph{Rates by step index.}
As shown in \Cref{tab:blind_step}, the longer the history, the more often the agents take the demonstrated action without the current screenshot.
With the current screenshot, the same rate stays within 59.0--73.2\% across all step bins.
Without it, the same rate is only 2.0--24.0\% at the first step, where the input is the instruction alone, and rises as previous actions accumulate, reaching 44.1--59.3\% from the 14th step on.
The increase persists when the termination steps are excluded, with a same rate of 43.0--53.5\% from the 14th step on.
Accordingly, the retention rate rises from 32.1--49.0\% at steps 2--4 to 53.8--67.5\% from the 14th step on.
As the history grows, the next action is thus increasingly determined before the current screen is read.
The same rate also tends to rise with the step index when no screenshot is given, from 2.0--26.0\% at the first step to 29.7--43.9\% at steps 9--13 and 26.3--48.3\% from the 14th step on.

Overall, the agents still take the demonstrated action without the current screenshot, and even without any screenshot, increasingly so as previous actions accumulate, which supports the hypothesis of \Cref{sec:intro}.

\section{Additional Experimental Results}
\label{sec:suppl:results}

In this section, we report additional results on task success (Appendix~\ref{sec:suppl:results:osworld}) and screen sensitivity (Appendix~\ref{sec:suppl:results:cuasense}).
We then detail the experiments on the sources of trajectories and screen descriptions (Appendix~\ref{sec:suppl:results:sources}) and the ablation study (Appendix~\ref{sec:suppl:results:ablation}), which also compares the image counterfactuals of \sname{} with simpler constructions.
Lastly, we examine the capabilities that \sname{} preserves (Appendix~\ref{sec:suppl:results:capabilities}), describe the qualitative results (Appendix~\ref{sec:suppl:results:qual}), and compare \sname{} with supervised fine-tuning (Appendix~\ref{sec:suppl:results:sft}).

\subsection{Task Success on OSWorld-Verified}
\label{sec:suppl:results:osworld}

As shown in \Cref{tab:osworld}, \sname{} improves the success rate of both policies on OSWorld-Verified, from 37.6\% to 48.0\% for Qwen3.5-9B and from 63.6\% to 68.3\% for UI-Venus-2-9B.
Both gains are significant under a per-task paired bootstrap, with 95\% confidence intervals of [+6.1, +14.6]~pp for Qwen3.5-9B and [+0.7, +8.7]~pp for UI-Venus-2-9B.
The bootstrap resamples the per-task differences between the two models over the 361 tasks 10,000 times with replacement and takes the percentile interval.
Across both policies, \sname{} improves every task category except OS for UI-Venus-2-9B, where the success rate decreases from 75.0\% to 70.8\%, a difference of a single task (18 \vs 17 successful tasks out of 24).

\paragraph{Repeated runs.}
The evaluation on OSWorld-Verified has no random seed to vary, since greedy decoding is used and the tasks and the initial state of the virtual machine are fixed.
The success rate still varies between runs, because GPU inference is not bitwise reproducible and because the environment is not fully deterministic, \eg, in the timing of the virtual machine and the responses of live websites.
To measure this variation, we evaluate each model three times under the same configuration, where the first run is the one reported in \Cref{tab:osworld}.
As shown in \Cref{tab:repeats}, \sname{} improves the mean success rate over the three runs from 37.6\% to 46.6\% for Qwen3.5-9B and from 63.2\% to 67.4\% for UI-Venus-2-9B, and every run with \sname{} is above every run of its base model.

\begin{table}[h]
  \centering
  \small
  \setlength{\tabcolsep}{3.5pt}
  \caption{\textbf{Repeated runs on OSWorld-Verified.} Success rate (\%) of each model by task category, as the mean and standard deviation over three evaluation runs. The first run is the one reported in \Cref{tab:osworld}, and bold marks the higher mean of each pair.}
  \label{tab:repeats}
  \resizebox{\linewidth}{!}{%
  \begin{tabular}{l ccccc c}
    \toprule
    Model & OS & Office & Daily & Prof. & Workflow & Overall \\
    \midrule
    Qwen3.5-9B & 59.7{\scriptsize$\pm$6.4} & 28.5{\scriptsize$\pm$0.5} & 51.2{\scriptsize$\pm$2.6} & 53.7{\scriptsize$\pm$7.2} & 23.4{\scriptsize$\pm$1.1} & 37.6{\scriptsize$\pm$0.2} \\
    \rowcolor{oursbg} \textbf{+\sname{} (Ours)} & \textbf{68.1}{\scriptsize$\pm$10.5} & \textbf{39.9}{\scriptsize$\pm$2.0} & \textbf{58.6}{\scriptsize$\pm$3.1} & \textbf{64.6}{\scriptsize$\pm$3.1} & \textbf{29.8}{\scriptsize$\pm$1.4} & \textbf{46.6}{\scriptsize$\pm$1.3} \\
    \midrule
    UI-Venus-2-9B & 73.6{\scriptsize$\pm$2.4} & \textbf{70.0}{\scriptsize$\pm$0.9} & 66.8{\scriptsize$\pm$1.9} & 64.6{\scriptsize$\pm$2.4} & 48.1{\scriptsize$\pm$1.6} & 63.2{\scriptsize$\pm$0.6} \\
    \rowcolor{oursbg} \textbf{+\sname{} (Ours)} & \textbf{80.6}{\scriptsize$\pm$8.7} & 69.8{\scriptsize$\pm$2.6} & \textbf{73.3}{\scriptsize$\pm$2.0} & \textbf{70.7}{\scriptsize$\pm$3.1} & \textbf{54.1}{\scriptsize$\pm$0.7} & \textbf{67.4}{\scriptsize$\pm$0.9} \\
    \bottomrule
  \end{tabular}}
\end{table}

\subsection{Screen Sensitivity on CUASense}
\label{sec:suppl:results:cuasense}

As shown in \Cref{tab:sensitivity}, \sname{} raises the SSI over all inputs from 54.7 to 63.0 for Qwen3.5-9B and from 72.1 to 75.5 for UI-Venus-2-9B, the latter being the highest among the evaluated open-weight models.
Both gains are significant under a per-input paired bootstrap, with 95\% confidence intervals of [+4.5, +12.0] for Qwen3.5-9B and [+0.7, +6.2] for UI-Venus-2-9B.
The bootstrap resamples the 200 inputs 10,000 times with replacement, recomputes the SSI of both models on each resample, and takes the percentile interval of their difference.
The gain appears at both levels and is larger on the screen-level edits (+9.7 and +4.5) than on the element-level edits (+6.4 and +2.3).

\paragraph{Relation to task success.}
\Cref{fig:ssi_osworld} plots the success rate on OSWorld-Verified against the SSI of the thirteen models in \Cref{tab:sensitivity}.
The two measures are positively correlated, with a Pearson correlation of $r{=}0.72$ ($p{<}0.01$) and a Spearman correlation of $\rho{=}0.63$ ($p{<}0.05$) under two-sided permutation tests.
\sname{} moves both base models toward a higher SSI and a higher success rate.
The success rates are taken from \Cref{tab:osworld}, except for GPT-5.4, whose success rate is reported by its developer~\citep{openai2026gpt54}.

\subsection{Sources of Trajectories and Screen Descriptions}
\label{sec:suppl:results:sources}

\paragraph{Rollouts.}
To collect trajectories without human demonstrations, the base policy, UI-Venus-2-9B, attempts each of 300 randomly sampled CUA-Gym~\citep{wang2026cuagym} tasks four times, for 1,200 episodes in total.
None of these tasks overlaps with OSWorld-Verified.
According to the reward function of each task, 232 episodes succeed, and we annotate them and construct counterfactual state pairs as in Appendices~\ref{sec:suppl:pairs:annotation}--\ref{sec:suppl:pairs:image}.
Failed episodes are not used as training targets, but their screenshots are added to the element bank from which image counterfactuals are retrieved.

\paragraph{Self-policy descriptions.}
To also remove the annotator, we use the reasoning that the policy produces in the successful episodes as the screen description.
Since this reasoning is not a list of statements, we construct only image counterfactuals.

\paragraph{Results.}
As shown in \Cref{tab:sources}, \sname{} trained as in Appendix~\ref{sec:suppl:impl:train} improves UI-Venus-2-9B from 63.6\% to 68.7\% with the rollouts, comparable to 68.3\% with AgentNet, and still reaches 68.6\% when the screen descriptions also come from the policy itself.
SFT, which maximizes the likelihood of the annotated responses on the same trajectories, reaches 61.2\% with AgentNet and 66.9\% with the rollouts, remaining below \sname{} in both cases.
With the rollouts, it is trained on all steps of the successful episodes, about 3.2 times as many as \sname{} (5,418 \vs 1,692).
We detail the SFT baseline in Appendix~\ref{sec:suppl:results:sft}, together with its results for Qwen3.5-9B and on CUASense.

\subsection{Ablation Study}
\label{sec:suppl:results:ablation}

We examine how each type of counterfactual alone compares with both types and whether the image counterfactual of \sname{} can be replaced by simpler constructions such as the random crop or masking of prior work.
We also examine whether the gain depends on how the objective combines the two types of counterfactuals.

\paragraph{Effect of counterfactual types.}
As shown in \Cref{tab:ablation_type}, each type of counterfactual alone improves Qwen3.5-9B, from 37.6\% to 40.6\% with the text counterfactuals and to 41.9\% with the image counterfactuals, but neither reaches the 48.0\% obtained with both types.
These three models are trained on the same 1K trajectories with the recipe of Appendix~\ref{sec:suppl:impl:train}, and the two models with a single type use only the steps and counterfactuals of that type.
Of the 3,037 steps with a counterfactual, 1,111 have both types, 963 have only a text counterfactual, and 963 have only an image counterfactual (\Cref{tab:data_stats}).
Each single type thus covers 2,074 steps and both types together about 1.5 times as many, so training takes 62 updates with a single type but 91 with both types.

The difference in updates is part of what combining the two types offers, since each type is available at steps where the other is not, and only the model with both types can use all of these steps.
To isolate the gain of each type from the number of updates, we also train each model with a single type for the same 91 updates, which amounts to about 1.5 passes over its steps.
As shown in \Cref{tab:ablation_type_updates}, the success rate is then 39.6\% with the text counterfactuals and 44.6\% with the image counterfactuals, still below the 48.0\% obtained with both types.

\begin{table}[h]
  \centering
  \small
  \setlength{\tabcolsep}{3.5pt}
  \caption{\textbf{Effect of each counterfactual type under the same number of updates.} OSWorld-Verified success rate (\%) of Qwen3.5-9B trained with 1K trajectories. The models with a single type are trained for the same 91 updates as the model with both types.}
  \label{tab:ablation_type_updates}
  \resizebox{\linewidth}{!}{%
  \begin{tabular}{cc c ccccc c}
    \toprule
    Text & Image & Updates & OS & Office & Daily & Prof. & Workflow & Overall \\
    \midrule
    \redx & \redx & -- & 54.2 & 29.0 & 48.7 & 61.2 & 22.3 & 37.6 \\
    \greencheck & \redx & 91 & 62.5 & 31.6 & 53.6 & 59.2 & 21.9 & 39.6 \\
    \redx & \greencheck & 91 & 66.7 & 42.7 & 58.9 & 53.1 & 24.6 & 44.6 \\
    \rowcolor{oursbg} \greencheck & \greencheck & 91 & 79.2 & 41.0 & 58.9 & 65.3 & 30.5 & 48.0 \\
    \bottomrule
  \end{tabular}}
\end{table}

\paragraph{Effect of the image counterfactual construction.}
\sname{} edits a single element of $o_t$ with real pixels, which keeps the counterfactual as plausible as the annotated step, in contrast to the noise or random crops of prior work (\Cref{sec:method:pairs}).
To examine this design, we train Qwen3.5-9B with both types of counterfactuals and replace only the edited screenshot $o_t^-$ at the 2,074 steps that have an image counterfactual, keeping everything else unchanged.
We compare the \emph{element edit} of \sname{} with three simpler constructions:
\begin{itemize}
  \item \emph{Previous screenshot}: the previous screenshot $o_{t-1}$ in place of $o_t^-$.
  \item \emph{Random crop}: the random crop of mDPO~\citep{wang2024mdpo}, which covers 1--20\% of the area of $o_t$ and is resized to the original resolution.
  \item \emph{Random masking}: the random masking of PAPO~\citep{wang2026papo}, with patches of 16$\times$16 pixels that are each blacked out independently with a probability of 0.6.
\end{itemize}
Each crop and mask is sampled once per step.

As shown in \Cref{tab:imgcf}, the element edit gives the highest success rate and the highest SSI.
On OSWorld-Verified, it reaches 48.0\%, at least 3.3~pp above the other constructions.
On CUASense, it raises the SSI from 54.7 to 63.0, whereas the previous screenshot leaves it at 55.5, and the random crop and the random masking lower it to 49.9 and 50.1, respectively.
However, these three models often fail to produce an action on CUASense, in 32\%, 27\%, and 25\% of their responses, respectively.
Over the responses that contain an action, the SSI is 59.4 with the random crop and 60.0 with the random masking, above the base model but below the element edit.
The previous screenshot reaches 68.1 on these responses, since the screen-level edits of CUASense also replace $o_t$ with $o_{t-1}$, \ie, the model is trained on the same edit on which it is evaluated.

\begin{table}[h]
  \centering
  \small
  \setlength{\tabcolsep}{6pt}
  \caption{\textbf{Effect of the image counterfactual construction.} Success rate (\%) on OSWorld-Verified and SSI ($\times 100$) over all inputs of CUASense. The first row is the base model. All trained models use the text counterfactuals of \sname{} and differ only in the image counterfactual. Parentheses denote the change from the base model.}
  \label{tab:imgcf}
  \begin{tabular}{l cc}
    \toprule
    Image counterfactual & OSWorld-Verified & CUASense \\
    \midrule
    \multicolumn{3}{l}{\textit{Qwen3.5-9B}} \\
    -- & 37.6 & 54.7 \\
    Previous screenshot & 44.7\,\gain{+7.1} & 55.5\,\gain{+0.8} \\
    Random crop~\citep{wang2024mdpo} & 41.4\,\gain{+3.8} & 49.9\,\loss{$-$4.8} \\
    Random masking~\citep{wang2026papo} & 44.0\,\gain{+6.4} & 50.1\,\loss{$-$4.6} \\
    \rowcolor{oursbg} Element edit & 48.0\,\gain{+10.4} & 63.0\,\gain{+8.3} \\
    \bottomrule
  \end{tabular}
\end{table}

\paragraph{Effect of the objective.}
As shown in \Cref{tab:ablation_objective}, a softmax variant~\citep{chen2024sdpo} of the objective also improves Qwen3.5-9B, from 37.6\% to 45.4\%, compared with 48.0\% with the pairwise objective of Equation~\ref{eq:total}.
It replaces the two pairwise terms with a single term that normalizes the annotated step against all counterfactuals of the step.
With the notation of \Cref{sec:method:objective}, writing the exponentiated rewards of the annotated step, the text counterfactual, and the image counterfactual as
\begin{equation}
  \begin{aligned}
    w^{+} &= \exp r_\theta(y_t^+ \mid x_t^+), \\
    w_{\mathrm{txt}} &= \exp r_\theta(y_t^- \mid x_t^+), \\
    w_{\mathrm{img}} &= \exp r_\theta(y_t^+ \mid x_t^-),
  \end{aligned}
\end{equation}
we define the objective as
\begin{equation}
  \begin{gathered}
    \mathcal{L}_{\mathrm{soft}} = -\log \frac{w^{+}}{w^{+} + \mathbbm{1}_{\mathrm{txt}}\, w_{\mathrm{txt}} + \mathbbm{1}_{\mathrm{img}}\, w_{\mathrm{img}}}, \\
    \mathcal{L} = \mathcal{L}_{\mathrm{soft}} + \lambda\,\mathcal{L}_{\mathrm{anc}},
  \end{gathered}
\end{equation}
where $\mathcal{L}_{\mathrm{anc}}$ is the anchor term of Equation~\ref{eq:total} and the hyperparameters are unchanged.
For a step with a single counterfactual, $\mathcal{L}_{\mathrm{soft}}$ coincides with the corresponding pairwise term, so the two objectives differ only on the 1,111 steps that have both types.

\subsection{Preserved Capabilities}
\label{sec:suppl:results:capabilities}

\paragraph{Element localization.}
\sname{} does not supervise element localization directly, as its counterfactuals change a statement or a UI element rather than the coordinates of an action.
As shown in \Cref{tab:grounding}, the localization accuracy of both policies is preserved, with all changes within $\pm$1~pp except for a 2.7~pp gain of Qwen3.5-9B on ScreenSpot-Pro.

\begin{table}[h]
  \centering
  \small
  \setlength{\tabcolsep}{4pt}
  \caption{\textbf{Element localization accuracy (\%)} on ScreenSpot-v2 (SS-v2), ScreenSpot-Pro (SS-Pro), and OSWorld-G. Values of other models are taken from the official leaderboards where available and from the corresponding papers otherwise. Parentheses denote the change from the base model, and bold marks the better of each pair.}
  \label{tab:grounding}
  \begin{tabular}{l ccc}
    \toprule
    Model & SS-v2 & SS-Pro & OSWorld-G \\
    \midrule
    Qwen2.5-VL-7B~\citep{bai2025qwen25vl} & 86.5 & 26.8 & 31.4 \\
    UI-TARS-72B~\citep{qin2025uitars} & 90.3 & 38.1 & 57.1 \\
    JEDI-7B~\citep{xie2025jedi} & 91.7 & 39.5 & 54.1 \\
    EvoCUA-8B~\citep{xue2026evocua} & 85.2 & 45.4 & 55.1 \\
    OpenCUA-7B~\citep{wang2025opencua} & 92.3 & 50.0 & 55.3 \\
    UI-Venus-7B~\citep{gu2025uivenus} & 94.1 & 50.8 & 58.8 \\
    Qwen3-VL-8B~\citep{qwen2025qwen3vl} & -- & 54.6 & 58.2 \\
    GUI-Owl-7B~\citep{ye2025mobileagentv3} & 92.8 & 54.9 & 55.9 \\
    GTA1-7B~\citep{yang2025gta1} & 93.4 & 55.5 & 60.1 \\
    \midrule
    Qwen3.5-9B & \textbf{93.7} & 61.9 & 63.3 \\
    \rowcolor{oursbg}
    \textbf{+\sname{} (Ours)} & \textbf{93.7}\,\gain{+0.0} & \textbf{64.6}\,\gain{+2.7} & \textbf{64.2}\,\gain{+0.9} \\
    \midrule
    UI-Venus-2-9B & 95.9 & \textbf{72.4} & 74.5 \\
    \rowcolor{oursbg}
    \textbf{+\sname{} (Ours)} & \textbf{96.2}\,\gain{+0.3} & 72.2\,\loss{$-$0.2} & \textbf{75.4}\,\gain{+0.9} \\
    \bottomrule
  \end{tabular}
\end{table}

\paragraph{General multi-modal capabilities.}
As shown in \Cref{tab:general}, \sname{} also preserves general multi-modal capabilities, which we evaluate under the protocol of Appendix~\ref{sec:suppl:impl:eval}.
For both policies, the scores on MMMU, MMStar, and OCRBench change by less than one point ($-0.9$ to $+0.2$), which is smaller than the standard error of a single score on these benchmarks (1.0--1.4 points for 900 to 1,500 questions).
The gain on computer use tasks therefore does not come at the cost of general multi-modal capabilities.

\begin{table}[h]
  \centering
  \small
  \caption{\textbf{General multi-modal benchmarks.} Accuracy (\%) on MMMU (validation), MMStar, and OCRBench. Parentheses denote the change from the base model, and bold marks the better of each pair.}
  \label{tab:general}
  \begin{tabular}{l ccc}
    \toprule
    Model & MMMU & MMStar & OCRBench \\
    \midrule
    Qwen3.5-9B & \textbf{76.9} & 77.3 & 88.7 \\
    \rowcolor{oursbg}
    \textbf{+\sname{} (Ours)} & 76.7\,\loss{$-$0.2} & \textbf{77.5}\,\gain{+0.2} & \textbf{88.9}\,\gain{+0.2} \\
    \midrule
    UI-Venus-2-9B & \textbf{77.3} & \textbf{76.9} & \textbf{83.2} \\
    \rowcolor{oursbg}
    \textbf{+\sname{} (Ours)} & 76.4\,\loss{$-$0.9} & 76.6\,\loss{$-$0.3} & 83.1\,\loss{$-$0.1} \\
    \bottomrule
  \end{tabular}
\end{table}

\subsection{Qualitative Results}
\label{sec:suppl:results:qual}

\begin{figure}[t]
  \centering
  \includegraphics[width=\linewidth]{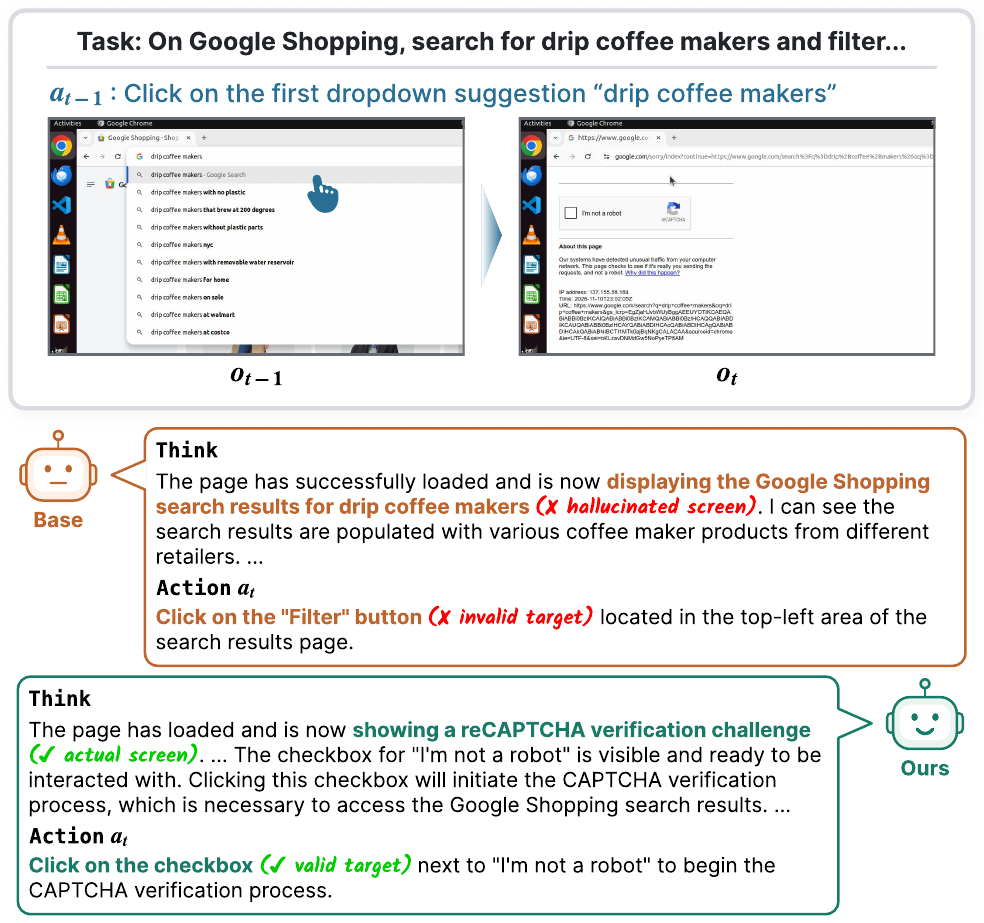}
  \caption{\textbf{Recognition of an unexpected page.} The search leads to a CAPTCHA page instead of the results. Base states that the search results are displayed, whereas Ours reads the CAPTCHA page and targets its checkbox.}
  \label{fig:qual_captcha}
\end{figure}

We describe the two examples in \Cref{fig:qual_bluetooth,fig:qual_gimp} and an additional example in \Cref{fig:qual_captcha}.
Each example compares the abridged responses of Qwen3.5-9B and its \sname{} counterpart on OSWorld-Verified at a step where an action does not have its intended effect.

\paragraph{Termination on an unchanged screen.}
In \Cref{fig:qual_bluetooth}, the task asks to switch on Bluetooth on a machine without a Bluetooth adapter, so the task is infeasible and the correct response is to report failure.
Both models open the Bluetooth settings and click the toggle, which does not respond, while the page keeps showing ``No Bluetooth Found''.
The base model states that the switch now appears in the on position and terminates with success.
In contrast, the \sname{} model states that the click did not register and that the toggle remains off, and clicks the toggle again.
When the screen still does not change, it concludes from the message on the page that the machine has no Bluetooth hardware and terminates with failure, which is the correct outcome.

\paragraph{Recovery from an unintended effect.}
In \Cref{fig:qual_gimp}, the task asks to tone down the brightness of a photo, and both models click the brightness value to type a negative number.
In GIMP, the brightness control combines a slider with its numeric value, so the click sets the brightness to 119 according to the horizontal position of the pointer and makes the photo brighter.
Right after the click, before any corrective action, the base model states that the brightness ``has been successfully reduced from 119 to 0'' and that the image is darker, although the screen shows a brightness of 119 and a brighter photo.
In contrast, the \sname{} model states that the value shows 119 and that the previous click increased the brightness.
It then selects the value, replaces it with $-20$, and confirms the dialog, completing the task.

\paragraph{Recognition of an unexpected page.}
In \Cref{fig:qual_captcha}, the task asks to search for a product on Google Shopping and filter the results.
Each model submits the search, but the site returns a verification page with a notice and a checkbox instead of the results page.
The base model states that the search results are displayed, mentions product listings with prices and retailers that are not on the screen, and clicks a ``Filter'' button that does not exist.
It names the verification page one step later, but again reports search results several steps afterwards while the verification is still in progress.
In contrast, the \sname{} model, at the same page in its own run, states that a verification challenge is shown and targets the checkbox with its action.

\subsection{Comparison with Supervised Fine-Tuning}
\label{sec:suppl:results:sft}

\paragraph{Setup.}
To examine whether the gain of \sname{} can be obtained by imitation, we compare \sname{} with supervised fine-tuning (SFT) on the same trajectories.
SFT maximizes the likelihood of a target response at each step, and we consider three targets that differ in the description preceding the action:
\begin{itemize}
  \item \emph{None}: the action of AgentNet~\citep{wang2025opencua} alone.
  \item \emph{AgentNet}: the observation and thought of AgentNet, followed by the action, where the observation describes the current screen.
  \item \emph{Annotator}: the screen description of the annotator, followed by the action, which is the annotated response $y_t^+$ of \sname{} (\Cref{sec:method:pairs}).
\end{itemize}
We train the first two targets on Qwen3.5-9B and the third on both policies.
Whereas \sname{} is trained only on the 3,037 steps with a counterfactual (\Cref{tab:data_stats}), SFT requires no counterfactual, so we train it on all 13.7K steps after the first step of each trajectory.
Its hyperparameters follow \Cref{tab:hparams} except for the learning rate, which we lower to $10^{-6}$ because preliminary runs with higher learning rates substantially lowered the success rate.

\paragraph{Results.}
As shown in \Cref{tab:sft}, \sname{} outperforms every SFT model on both benchmarks.
On OSWorld-Verified, no SFT model improves the success rate.
For Qwen3.5-9B, whose base model reaches 37.6\%, SFT reaches 37.5\% with the action alone, 34.6\% with the descriptions of AgentNet, and 35.9\% with the annotated descriptions, and for UI-Venus-2-9B, SFT lowers the success rate from 63.6\% to 61.2\%.
\sname{} reaches 48.0\% and 68.3\%, outperforming SFT with the same descriptions by 12.1~pp and 7.1~pp.
On CUASense, imitating the action alone leaves the SSI of Qwen3.5-9B near that of the base model (55.5 \vs 54.7).
Adding the descriptions of AgentNet raises it to 59.4, whereas the annotated descriptions lower it to 50.4 for Qwen3.5-9B and from 72.1 to 65.9 for UI-Venus-2-9B.
\sname{}, trained with the same annotated descriptions, reaches 63.0 and 75.5.

\begin{table}[h]
  \centering
  \small
  \setlength{\tabcolsep}{6pt}
  \caption{\textbf{Comparison with supervised fine-tuning (SFT).} Success rate (\%) on OSWorld-Verified and SSI ($\times 100$) over all inputs of CUASense for models trained on the same AgentNet trajectories. Descriptions are annotated by Claude Sonnet~5.5 (Annotator), taken from the observation and thought of AgentNet (AgentNet), or omitted so that only the action is imitated (None). Parentheses denote the change from the base model.}
  \label{tab:sft}
  \begin{tabular}{l l cc}
    \toprule
    Descriptions & Objective & OSWorld-Verified & CUASense \\
    \midrule
    \multicolumn{4}{l}{\textit{Qwen3.5-9B}} \\
    -- & -- & 37.6 & 54.7 \\
    None & SFT & 37.5\,\loss{$-$0.1} & 55.5\,\gain{+0.8} \\
    AgentNet & SFT & 34.6\,\loss{$-$3.0} & 59.4\,\gain{+4.7} \\
    Annotator & SFT & 35.9\,\loss{$-$1.7} & 50.4\,\loss{$-$4.3} \\
    \rowcolor{oursbg} Annotator & \sname{} & 48.0\,\gain{+10.4} & 63.0\,\gain{+8.3} \\
    \midrule
    \multicolumn{4}{l}{\textit{UI-Venus-2-9B}} \\
    -- & -- & 63.6 & 72.1 \\
    Annotator & SFT & 61.2\,\loss{$-$2.4} & 65.9\,\loss{$-$6.2} \\
    \rowcolor{oursbg} Annotator & \sname{} & 68.3\,\gain{+4.7} & 75.5\,\gain{+3.4} \\
    \bottomrule
  \end{tabular}
\end{table}

These results show that imitating the demonstrated actions leaves the screen sensitivity unchanged, in line with Appendix~\ref{sec:suppl:problems}.
Imitating the descriptions of AgentNet recovers part of the SSI gain of \sname{} but none of its gain in success rate.
This is consistent with the fact that SSI measures whether the action depends on the screen rather than whether the task is completed, so a higher SSI does not by itself imply a higher success rate.
With the same descriptions as \sname{}, SFT improves neither measure, although it is trained on about 4.5 times as many steps of the same trajectories.

\section{Limitations}
\label{sec:suppl:limitations}

In this section, we discuss the limitations of \sname{} and of our evaluation.

\paragraph{Scope of the evaluation.}
We apply \sname{} to two policies of similar size, Qwen3.5-9B and UI-Venus-2-9B, and measure task success only on OSWorld-Verified under greedy decoding.
Whether the gain transfers to larger policies and to web or mobile environments remains to be examined.

\paragraph{Dependence on the annotator.}
\sname{} relies on an external annotator for the screen descriptions.
We remove the annotator only for UI-Venus-2-9B, where only image counterfactuals are available (Appendix~\ref{sec:suppl:results:sources}), and whether text counterfactuals can be constructed without an annotator remains open.

\paragraph{Measure of screen sensitivity.}
SSI measures whether the action depends on the current screen rather than whether the action is correct.
Sensitivity to the screen is therefore a necessary condition for a grounded action but not a sufficient condition for task success, as an action that changes with the screen can still be wrong.
The element-level edits of CUASense are constructed with the pipeline of our image counterfactuals (\Cref{sec:cuasense}), so the gain of \sname{} on these edits is measured on edits similar to those in its training, unlike its gain on the screen-level edits.
CUASense is also limited to 200 inputs from the 100 trajectories of AgentNetBench.

\end{document}